\documentclass[letterpaper]{article} 
\usepackage[preprint]{aaai2027}  
\usepackage[hyphens]{url}  
\usepackage{graphicx} 
\usepackage{natbib}  
\usepackage{caption} 
\usepackage{algorithm}
\usepackage{algorithmic}

\usepackage{newfloat}
\usepackage{listings}
\DeclareCaptionStyle{ruled}{labelfont=normalfont,labelsep=colon,strut=off} 
\floatstyle{ruled}
\newfloat{listing}{tb}{lst}{}
\floatname{listing}{Listing}

\usepackage{booktabs}

\usepackage{amsmath}
\usepackage{amssymb}
\usepackage{amsthm}
\usepackage{multirow}

\usepackage{xcolor}
\usepackage{array}

\definecolor{GrammarBlue}{RGB}{43,76,155}
\definecolor{HeaderBlue}{RGB}{222,224,250}
\definecolor{PrefixGray}{RGB}{246,247,249}
\definecolor{ActionBlue}{RGB}{237,242,252}
\definecolor{CorrectGreen}{RGB}{232,246,235}
\definecolor{CorrectBorder}{RGB}{74,139,88}

\usepackage{xcolor}
\usepackage{booktabs}

\definecolor{GrammarHeader}{RGB}{218,229,241}
\definecolor{GrammarBody}{RGB}{247,249,252}

\newcommand{\sqlnt}[1]{%
    \texttt{\char`<#1\char`>}%
}
\lstdefinelanguage{LarkGrammar}{
    sensitive=true,
    alsoletter={_},
    morecomment=[l]{//},
    commentstyle=\itshape,
    morestring=[b]",
    morekeywords={start},
    keywordstyle=\bfseries
}

\lstdefinestyle{grammarstyle}{
    language=LarkGrammar,
    basicstyle=\footnotesize\ttfamily,
    numbers=left,
    numberstyle=\footnotesize,
    numbersep=8pt,
    stepnumber=1,
    numberblanklines=true,
    xleftmargin=2em,
    columns=fullflexible,
    keepspaces=true,
    showstringspaces=false,
    breaklines=true,
    breakatwhitespace=false,
    breakindent=1.5em,
    breakautoindent=true,
    tabsize=2
}

\newcommand{\FullWidthGrammarListing}[5]{%
\begin{listing*}[t]
    \caption{#4}
    \label{#5}
    \lstinputlisting[
        style=grammarstyle,
        firstline=#2,
        lastline=#3,
        firstnumber=#2
    ]{#1}
\end{listing*}%
}

\title{CliGen: Layer-Contrastive Intervention for Grammar-Constrained Generation of Large Language Models}
\author{
    Wenjie Yang\textsuperscript{\rm 1},
    Shaobin Shi\textsuperscript{\rm 1,2},
    Zhifeng Hao\textsuperscript{\rm 1,3},
    Boyan Xu\textsuperscript{\rm 1,4}\corresponding
}

\affiliations{
    \textsuperscript{\rm 1}Guangdong University of Technology, Guangzhou, China\\
    \textsuperscript{\rm 2}OceanBase, Ant Group, China\\
    \textsuperscript{\rm 3}College of Science, Shantou University, Shantou, China\\

    \textsuperscript{\rm 4}Guangdong Provincial Key Laboratory of Media Convergence and Digital Creativity, Guangzhou, China\\
    ywj51482@gmail.com, d7inshi@gmail.com,
    haozhifeng@stu.edu.cn, hpakyim@gmail.com
}

\begin{document}

\maketitle

\begin{abstract}

Grammar-constrained decoding is widely used to generate structured outputs that must satisfy explicit formal constraints. However, grammatical validity alone does not resolve semantic competition among multiple legal structural branches. Standard grammar-constrained decoders primarily enforce validity by eliminating invalid tokens, but do not revise the model's preferences among the remaining legal alternatives. Consequently, a model may select a task-inconsistent yet grammatically legal branch, producing an output that satisfies the grammar but fails the task. To address this limitation, we propose \emph{\textbf{CliGen}}, short for \emph{\textbf{Layer-Contrastive Intervention for Grammar-Constrained Generation}}, a training-free decoding method for improving branch selection in grammar-constrained generation. CliGen aggregates layer-wise legal-token predictions into a grammar-induced action space, dynamically selects the intermediate layer that maximally disagrees with the final-layer action distribution, and selectively reweights legal actions when this disagreement exceeds a threshold. The adjusted action distribution is then projected back to the legal-token space through a minimum-KL projection that preserves within-action token proportions. CliGen requires no parameter updates, additional Transformer forward passes, backtracking, or regeneration. Experiments on Text-to-SQL, privacy-preserving generation, and natural language-to-visualization across seven models from three model families show that CliGen improves task-specific performance with low inference overhead. On Text-to-SQL, compared with validator-guided backtracking, CliGen improves execution accuracy by up to 33.7 percentage points while reducing inference latency by up to 71.9\%. 
\end{abstract}

\begin{links}
    \link{Code}{https://github.com/DMIRLAB-Group/CliGen}
\end{links}

\section{Introduction}
\begin{figure}[t]
    \centering
    \includegraphics[width=\columnwidth]{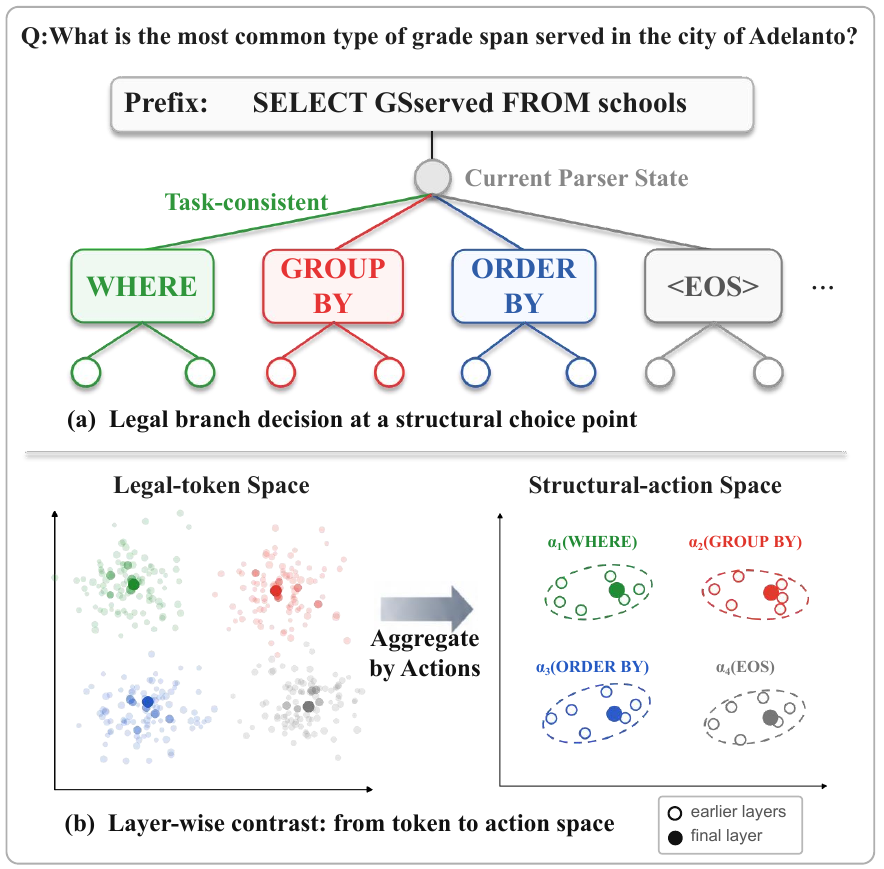}
    \caption{ Motivation of CliGen. (a) Multiple continuations may be grammatically valid at a structural choice point, while only one is consistent with input semantics. (b) Aggregating legal-token probabilities into grammar-induced actions exposes layer-wise differences at the granularity of structural decisions. }
    \label{fig:motivation}
\end{figure}



Large language models (LLMs) are increasingly used to generate structured outputs, such as program code, database queries, configuration files, and visualization specifications. Unlike open-ended text generation, success in these tasks requires outputs to be both semantically consistent with the input and structurally valid under explicit formal constraints. Grammar-constrained decoding therefore incorporates formal grammars and incremental parsing into autoregressive generation, restricting each next-token choice to continuations that remain grammatically completable \cite{yin-neubig-2017-syntactic, scholak2021picardparsingincrementallyconstrained, gcd,Beurer_Kellner_2023}. Recent methods have further improved the generality and efficiency of grammar enforcement through input-dependent grammars, lexical alignment, precomputed indices, and optimized grammar execution \cite{willard2023efficientguidedgenerationlarge, dong2025xgrammarflexibleefficientstructured, beurerkellner2024guidingllmsrightway}. Despite these advances, their decoding decisions remain primarily concerned with whether a candidate continuation preserves the grammatical completability of the current prefix.


Existing methods mainly address this gap through two complementary strategies. One line of work applies grammar masking during decoding to exclude illegal continuations and guarantee grammatical validity \cite{gcd,ugare2024syncodellmgenerationgrammar}. However, because local masking preserves the relative ordering among currently legal tokens, it cannot by itself correct the model's preference for a grammatically legal yet semantically inappropriate branch. A complementary line of work uses executors, task-specific validators, or external feedback to detect errors after a structural fragment has been generated, and then invokes backtracking or regeneration \cite{itergen}. Although such methods can exploit explicit task feedback, they typically require additional generation, validation, and correction, thereby increasing inference cost. As illustrated in Figure~\ref{fig:motivation}(a), multiple structural branches may remain grammatically admissible at the same parser state, even though only one is consistent with the input semantics. This gap between grammatical validity and task correctness suggests that structured generation must not only exclude invalid continuations, but also distinguish among competing legal branches according to the input semantics \cite{banerjee2025crane,raspanti-etal-2025-grammar}.



At a given parser state, legal next-token candidates may correspond to different productions, fields, operators, or successor structures. We group legal tokens that enter the same successor grammar branch into a \emph{\textbf{structural action}}, and refer to the generation paths initiated by different actions as \emph{\textbf{structural branches}}. A model may therefore select a branch that is grammatically admissible yet inconsistent with the input semantics. Once made, such a decision can steer subsequent generation toward a locally valid but task-incorrect structure. This raises the central question of this work: 
\emph{How can we improve semantic selection among grammatically valid structural branches using only internal model signals, while minimally perturbing the decoding distribution?}
To address this question, we investigate whether predictive changes across Transformer layers can provide an internal signal for selecting among legal structural branches. Prior work has shown that token predictions evolve with network depth and that distributional differences across models, contexts, or layers can reveal changes in generation preferences \cite{belrose2025elicitinglatentpredictionstransformers, dola,li2023contrastivedecodingopenendedtext,cad}. However, in structured generation, direct comparison in the full vocabulary space may be dominated by lexical substitutions, formatting tokens, and local continuations that do not alter the underlying structural decision. As illustrated in Figure~\ref{fig:motivation}(b), aggregating legal-token probabilities into grammar-induced structural actions suppresses such token-level variation and exposes layer-wise differences at the granularity of structural branch decisions. This motivates using structural actions, rather than individual tokens, as the comparison space for detecting unstable branch preferences. 

Based on this idea, we propose \emph{\textbf{CliGen}} (\emph{Layer-Contrastive Intervention for Grammar-Constrained Generation}), a training-free decoding method for grammar-constrained generation. CliGen projects layer-wise legal-token predictions into a grammar-induced action space and uses layer-wise action disagreement as an internal signal for selective intervention. It dynamically selects a reference intermediate layer, selectively reallocates probability mass among legal actions only when intervention is necessary, and maps the adjusted action distribution back to the legal-token space through a minimum-KL projection. CliGen reuses representations produced by the standard forward pass and requires no parameter updates, additional Transformer forward passes, backtracking, or regeneration. When no intervention is triggered, it reduces exactly to standard grammar-constrained decoding.





Our main contributions are as follows: \begin{itemize} 

\item \textbf{Grammar-induced structural action modeling.} We formulate semantic misselection among grammar-valid structural branches as a distinct decoding problem and introduce structural actions that group legal tokens according to the successor grammar branches they enter. This action-level representation makes competing structural decisions explicit under the current parser state. 

\item \textbf{Selective layer-contrastive intervention.} We propose CliGen, a training-free decoding method that uses layer-wise disagreement in the structural action space as an internal signal for selective intervention. CliGen dynamically selects a reference layer, reweights competing legal actions only when their disagreement exceeds a threshold, and projects the adjusted action distribution back to legal tokens with minimum distributional perturbation. 

\item \textbf{Evaluation across tasks and model families.} We evaluate CliGen on Text-to-SQL, privacy-preserving generation, and natural language-to-visualization using seven models from three model families. The results demonstrate broad improvements in task-specific performance with low inference overhead, and show a favorable accuracy--efficiency trade-off relative to validator-guided backtracking in most evaluated settings. \end{itemize}

\section{Preliminaries and Problem Formulation}
\label{sec:preliminaries}

\begin{figure}[t]
    \centering

    {\small
    \colorbox{GrammarBody}{%
        \begin{tabular}{
            @{\hspace{0.55em}}
            l
            @{\hspace{0.55em}}
            c
            @{\hspace{0.55em}}
            l
            @{\hspace{0.55em}}
        }
        \multicolumn{3}{c}{%
            \colorbox{GrammarHeader}{%
                \makebox[0.86\columnwidth][c]{%
                    \strut\textbf{Input-Dependent SQL Grammar Fragment}%
                }%
            }%
        } \\
        \addlinespace[0.35em]

        \sqlnt{query\_tail}
            & \texttt{::=}
            & \sqlnt{where\_clause} \\

            & \texttt{|}
            & \sqlnt{group\_clause} \\

            & \texttt{|}
            & \sqlnt{order\_clause} \\

            & \texttt{|}
            & $\epsilon$ \\

        \addlinespace[0.35em]

        \sqlnt{where\_clause}
            & \texttt{::=}
            & \texttt{"WHERE"}\;
              \sqlnt{condition} \\

        \sqlnt{group\_clause}
            & \texttt{::=}
            & \texttt{"GROUP BY"}\;
              \sqlnt{column} \\

        \sqlnt{order\_clause}
            & \texttt{::=}
            & \texttt{"ORDER BY"}\;
              \sqlnt{expression} \\

        \addlinespace[0.2em]
        \end{tabular}%
    }
    }

    \caption{
    Simplified input-dependent SQL grammar fragment at a structural
    choice point. Given the current parser state, legal continuations
    are grouped according to the successor branches they enter, such as
    \texttt{WHERE}, \texttt{GROUP BY}, \texttt{ORDER BY}, or
    termination.
    }
    \label{fig:grammar-action-example}
\end{figure}

\begin{figure*}[t]
    \centering
    \includegraphics[width=\textwidth]{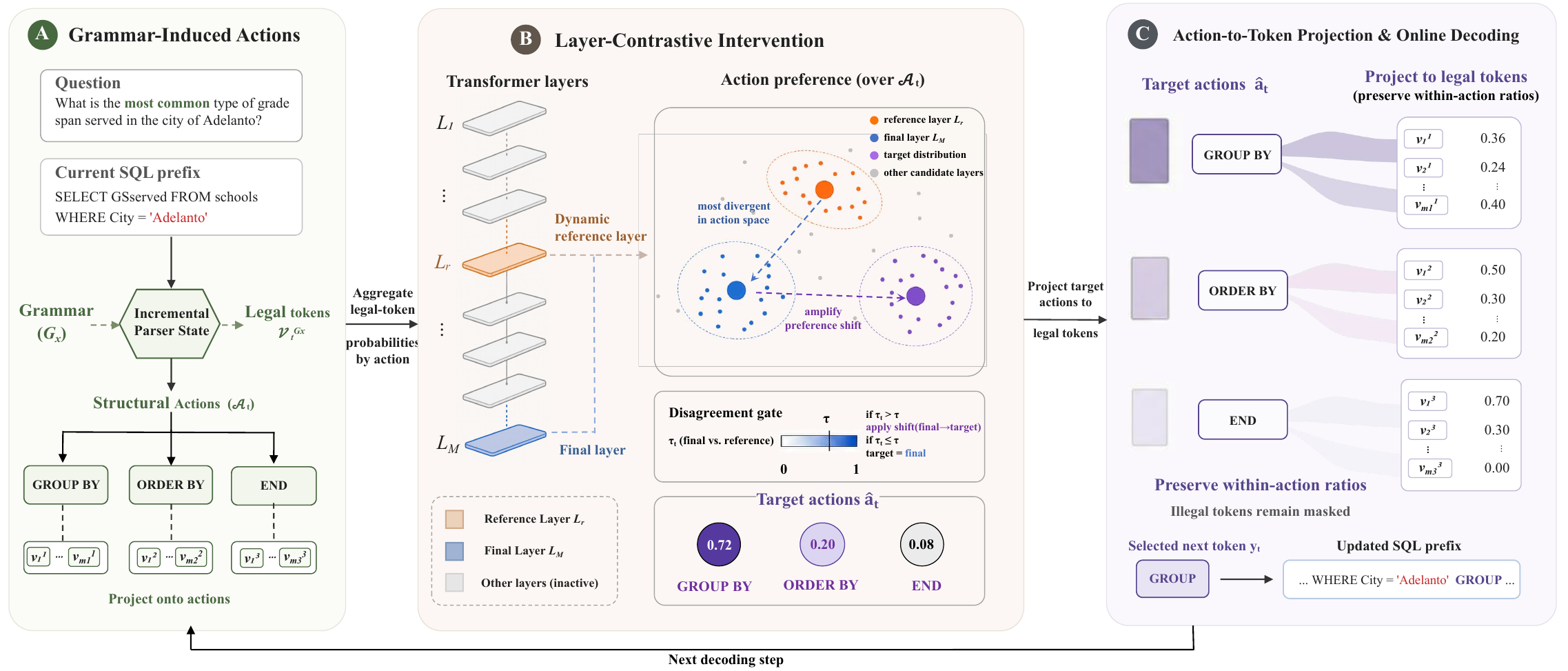}
    \caption{
        Overview of one online decoding step in CliGen.
        (A) Given the current prefix and parser state, the grammar backend identifies the legal next-token set and groups legal tokens into grammar-induced structural actions.
        (B) CliGen projects layer-wise token predictions into the action space, dynamically selects an intermediate reference layer, and applies a disagreement-gated contrastive intervention to obtain the target action distribution.
        (C) The adjusted action probabilities are projected back to legal tokens while preserving the relative token probabilities within each action; greedy decoding selects the next token, updates the output prefix, and advances the parser state for the next decoding step.
    }
    \label{fig:method}
\end{figure*}

\subsection{Grammar-Constrained Autoregressive Decoding}
\label{sec:gcd}

Given an input $x$ and a generated prefix $y_{<t}$, an
autoregressive language model parameterized by $\theta$ produces the
next-token distribution
$
p_t(v)
=
p_\theta(v\mid x,y_{<t}),
v\in\mathcal V,
$
where $\mathcal V$ is the model vocabulary.

Structured generation additionally requires every generated prefix to
remain compatible with an input-dependent grammar $G_x$. At decoding
step $t$, an incremental parser maintains a state $s_t$ and returns the
current legal token set $\mathcal V_t^{G_x}$. This set contains the
tokens whose decoded continuations remain extendable to a complete
output accepted by $G_x$.

Standard grammar-constrained decoding masks tokens outside the legal
support and renormalizes the model distribution:
\begin{equation}
p_t^{G_x}(v)
=
\frac{
p_t(v)\mathbf 1[v\in\mathcal V_t^{G_x}]
}{
\sum_{u\in\mathcal V_t^{G_x}}p_t(u)
},
\qquad
v\in\mathcal V.
\label{eq:gcd-distribution}
\end{equation}

After generating $y_t$, the parser consumes its decoded string and
updates the grammar state:
\begin{equation}
s_{t+1}
=
\delta_{G_x}
\left(
s_t,\operatorname{dec}(y_t)
\right),
\label{eq:parser-update}
\end{equation}
where $\delta_{G_x}$ is the incremental parser transition function.

This process guarantees that the generated prefix remains grammatically
completable. However, it only determines which tokens are legal and
does not distinguish legal continuations that enter different successor
grammar branches. Grammatical admissibility alone is therefore
insufficient for selecting the branch that best matches the input
semantics.

\subsection{Grammar-Induced Structural Actions}
\label{sec:structural-actions}

Grammar masking identifies the current legal support but does not expose
the structural choice represented by each legal token. As illustrated in
Figure~\ref{fig:grammar-action-example}, to make such
branch decisions explicit, the grammar backend partitions
$\mathcal V_t^{G_x}$ into a structural action set $\mathcal A_t$ through
the token-to-action mapping
\begin{equation}
\kappa_t:
\mathcal V_t^{G_x}
\rightarrow
\mathcal A_t.
\label{eq:token-action-map}
\end{equation}

Each legal token is fully consumed by the incremental parser. Tokens yielding identical parser states and viable candidate sets form one action. Shared-prefix or multi-production tokens remain in a common unresolved action, participating alongside
independent actions until later tokens distinguish the branches. Cross-terminal tokens are assigned after full consumption. For each $a\in\mathcal A_t$, its token support is
\begin{equation}
\mathcal V_t(a)
=
\left\{
v\in\mathcal V_t^{G_x}:
\kappa_t(v)=a
\right\}.
\label{eq:action-support}
\end{equation}

These supports form a disjoint partition of the legal token set:
$
\mathcal V_t^{G_x}
=
\bigsqcup_{a\in\mathcal A_t}
\mathcal V_t(a).
$

Aggregating the grammar-constrained token probabilities within each
support yields the corresponding action marginal:
\begin{equation}
\bar p_t(a)
=
\sum_{v\in\mathcal V_t(a)}
p_t^{G_x}(v),
\qquad
a\in\mathcal A_t.
\label{eq:base-action-distribution}
\end{equation}

Because the action supports partition $\mathcal V_t^{G_x}$,
$\bar p_t$ is a valid probability distribution over the current
structural branches. CliGen operates on this action distribution: it constructs a target action distribution $\widetilde q_t$ and then maps it back to the legal token space while preserving the relative token probabilities within each action.

\section{CliGen: Layer-Contrastive Intervention for
Grammar-Constrained Generation}
\label{sec:method}

As illustrated in Figure~\ref{fig:method}, CliGen inserts a selective action-level intervention between grammar masking and next-token selection. The grammar-induced partition provides the structural interface for this intervention, while layer-wise predictions from a single model forward pass provide the contrastive signal.

At step $t$, the model produces token predictions from a set of
candidate intermediate layers and from the final layer. Meanwhile, the
grammar backend provides the legal token set
$\mathcal V_t^{G_x}$, the structural action set $\mathcal A_t$, and the
mapping $\kappa_t$. Starting from the grammar-constrained distribution
in Eq.~\eqref{eq:gcd-distribution}, CliGen performs the following
single-step transformation:
\begin{equation}
\left\{
q_{\ell,t}
\right\}_{\ell\in\mathcal J\cup\{N\}}
\longrightarrow
\left\{
\bar q_{\ell,t}
\right\}_{\ell\in\mathcal J\cup\{N\}}
\longrightarrow
\widetilde q_t
\longrightarrow
\widetilde p_t
\longrightarrow
y_t,
\label{eq:CliGen-overview}
\end{equation}
where $\mathcal J\subseteq\{1,\ldots,N-1\}$ is the set of candidate
intermediate layers and $N$ denotes the final Transformer layer.

The first transformation projects token predictions into the current
structural action space. The second selectively adjusts action
probabilities according to their evolution across layers. The third
maps the adjusted action marginals back to legal tokens with minimum
distributional disturbance.

\subsection{Layer-Wise Action Projection}
\label{sec:action-projection}

\paragraph{Layer-wise token distributions.}

Intermediate Transformer representations encode evolving next-token preferences. CliGen uses the shared final normalization layer and vocabulary head to compare them. In implementation, only vocabulary-head rows for legal tokens are projected and normalized over the legal support, avoiding full-vocabulary logits for action-distribution computation.

Denoting the hidden state at layer $\ell$ and position $t$ by
$h_t^{(\ell)}$, and the shared normalization and output head by $\phi$,
the corresponding token distribution is
\begin{equation}
q_{\ell,t}(v)
=
\operatorname{softmax}
\left(
\phi\left(h_t^{(\ell)}\right)
\right)_v,
\qquad
v\in\mathcal V.
\label{eq:layer-token-distribution}
\end{equation}
Here $\ell\in\{1,\ldots,N\}$, and the final-layer prediction satisfies
$q_{N,t}=p_t$.

\paragraph{Projection onto legal actions.}

Directly comparing these distributions over the full vocabulary can
emphasize lexical or formatting variations that are irrelevant to the
current structural branch decision. CliGen therefore projects each
layer-wise prediction onto the grammar-induced action space.

For every $a\in\mathcal A_t$, token probabilities are aggregated over
its support and normalized over the current legal token set:
\begin{equation}
\bar q_{\ell,t}(a)
=
\frac{
\sum_{v\in\mathcal V_t(a)}
q_{\ell,t}(v)
}{
\sum_{u\in\mathcal V_t^{G_x}}
q_{\ell,t}(u)
},
\qquad
a\in\mathcal A_t.
\label{eq:layer-action-distribution}
\end{equation}

The resulting distribution $\bar q_{\ell,t}$ describes the structural
preference expressed at layer $\ell$, conditioned on the token being
legal under the current grammar state. We write
$\bar p_t=\bar q_{N,t}$ for the final-layer action distribution.
Because $q_{N,t}=p_t$, this distribution coincides with the action
marginal defined in Eq.~\eqref{eq:base-action-distribution}.

\subsection{Selective Action Reweighting via Layer Contrast}
\label{sec:contrastive-reweighting}

An action-level intervention is meaningful only when the current grammar
state admits more than one structurally distinguishable continuation.
If $|\mathcal A_t|<2$, no branch choice is present, and CliGen leaves the
base action distribution unchanged, i.e.,
$\widetilde q_t=\bar p_t$.

When multiple actions are available, the relevant structural preference
may emerge at different depths for different decoding positions.
CliGen therefore avoids using a fixed intermediate layer. Instead, it
selects the candidate layer whose action distribution differs most from
the final-layer distribution:
\begin{equation}
M_t
=
\arg\max_{\ell\in\mathcal J}
D_{\mathrm{JS}}
\left(
\bar p_t,
\bar q_{\ell,t}
\right).
\label{eq:reference-layer}
\end{equation}

This dynamic selection identifies the layer that provides the strongest
contrast with the final structural prediction at the current step. The
magnitude of this contrast is summarized by the normalized disagreement
score
\begin{equation}
r_t
=
\frac{
D_{\mathrm{JS}}
\left(
\bar p_t,
\bar q_{M_t,t}
\right)
}{
\ln 2
}.
\label{eq:action-disagreement}
\end{equation}
With natural logarithms, $r_t\in[0,1]$. The score measures how much the
action preference changes between the selected intermediate layer and
the final layer; it should not be interpreted as the probability that
the final prediction is incorrect.

Not every layer-wise fluctuation warrants intervention. To avoid
unnecessary distribution shifts, CliGen activates reweighting only when
the disagreement exceeds a threshold $\tau\in[0,1]$. Specifically,
$\widetilde q_t=\bar p_t$ when $r_t\le\tau$.

When $r_t>\tau$, the intervention strength is set to
$\lambda_t=\eta r_t$, where $\eta\ge0$ controls the overall adjustment
scale. CliGen then uses the final-layer action distribution as the
anchor and strengthens action preferences that become more pronounced
from the reference layer to the final layer:
\begin{equation}
\widetilde q_t(a)
=
\frac{
\displaystyle
\bar p_t(a)
\left(
\frac{
\bar p_t(a)
}{
\bar q_{M_t,t}(a)
}
\right)^{\lambda_t}
}{
\displaystyle
\sum_{b\in\mathcal A_t}
\bar p_t(b)
\left(
\frac{
\bar p_t(b)
}{
\bar q_{M_t,t}(b)
}
\right)^{\lambda_t}
},
\qquad
a\in\mathcal A_t.
\label{eq:action-reweighting}
\end{equation}

The ratio
$\bar p_t(a)/\bar q_{M_t,t}(a)$ captures the directional change of
action $a$ across network depth. A ratio greater than one indicates that
the final layers increase their preference for the action, whereas a
ratio below one indicates that the action is weakened. Consequently,
Eq.~\eqref{eq:action-reweighting} amplifies structural preferences that
emerge toward the final layer without replacing the final-layer
distribution with an intermediate-layer prediction.

When $\lambda_t=0$, the reweighting reduces exactly to
$\widetilde q_t=\bar p_t$.

\subsection{Minimum-KL Projection and Online Decoding}
\label{sec:min-kl-decoding}

The reweighted distribution $\widetilde q_t$ specifies how much
probability mass each structural action should receive, but it does not
determine how that mass should be distributed among the tokens belonging
to the same action. Arbitrarily modifying these within-action
probabilities would introduce token-level changes unrelated to the
structural intervention.

CliGen therefore realizes the target action marginals using the legal
token distribution that is closest to the base
grammar-constrained distribution. Denoting the probability simplex over
a finite set $S$ by $\Delta(S)$, the projected token distribution is
defined as
\begin{equation}
\widetilde p_t
=
\arg\min_{\pi\in\Delta(\mathcal V_t^{G_x})}
D_{\mathrm{KL}}
\left(
\pi\Vert p_t^{G_x}
\right)
\label{eq:min-kl-objective}
\end{equation}
subject to
\begin{equation}
\sum_{v\in\mathcal V_t(a)}
\pi(v)
=
\widetilde q_t(a),
\qquad
a\in\mathcal A_t.
\label{eq:min-kl-constraints}
\end{equation}

The constraints require the projected token distribution to reproduce
the adjusted action probabilities, while the KL objective prevents any
additional token-level distortion beyond that required by the
action-level intervention.

\paragraph{Proposition 1 (Minimum-KL action-to-token projection).}

Assume $\bar p_t(a)>0$ for every $a\in\mathcal A_t$. Then
Eqs.~\eqref{eq:min-kl-objective}--\eqref{eq:min-kl-constraints} admit a
unique solution. For every $v\in\mathcal V_t^{G_x}$,
\begin{equation}
\widetilde p_t(v)
=
p_t^{G_x}(v)
\frac{
\widetilde q_t(\kappa_t(v))
}{
\bar p_t(\kappa_t(v))
}.
\label{eq:min-kl-solution}
\end{equation}
For $v\notin\mathcal V_t^{G_x}$, we set
$\widetilde p_t(v)=0$. Moreover,
\begin{equation}
\widetilde p_t(\cdot\mid a)
=
p_t^{G_x}(\cdot\mid a),
\qquad
a\in\mathcal A_t,
\label{eq:within-action-preservation}
\end{equation}
and
\begin{equation}
D_{\mathrm{KL}}
\left(
\widetilde p_t
\Vert
p_t^{G_x}
\right)
=
D_{\mathrm{KL}}
\left(
\widetilde q_t
\Vert
\bar p_t
\right).
\label{eq:kl-equivalence}
\end{equation}

\paragraph{Proof.}

Consider any feasible distribution $\pi$ satisfying
Eq.~\eqref{eq:min-kl-constraints}. 
Its action marginal is fixed by the constraints, namely,
$\pi(a)=\sum_{v\in\mathcal V_t(a)}\pi(v)=\widetilde q_t(a)$.

For a token $v\in\mathcal V_t(a)$, both the candidate distribution and
the base distribution can be factorized into an action marginal and a
within-action conditional:
\begin{equation}
\pi(v)
=
\widetilde q_t(a)\pi(v\mid a),
\end{equation}
\begin{equation}
p_t^{G_x}(v)
=
\bar p_t(a)p_t^{G_x}(v\mid a).
\end{equation}

Substituting these factorizations into the KL divergence yields
\begin{equation}
\begin{aligned}
D_{\mathrm{KL}}
\left(
\pi\Vert p_t^{G_x}
\right)
&=
D_{\mathrm{KL}}
\left(
\widetilde q_t\Vert\bar p_t
\right)\\
&\quad+
\sum_{a\in\mathcal A_t}
\widetilde q_t(a)
D_{\mathrm{KL}}
\left(
\pi(\cdot\mid a)
\Vert
p_t^{G_x}(\cdot\mid a)
\right).
\end{aligned}
\label{eq:kl-decomposition}
\end{equation}

The first term is completely determined by the target action marginals.
The second term measures additional changes to the conditional token distribution within each action. 
Since every conditional KL divergence is nonnegative, the objective is minimized if and only if
$\pi(\cdot\mid a)=p_t^{G_x}(\cdot\mid a)$
for every action with positive target probability.

The minimizing distribution therefore satisfies
\begin{equation}
\widetilde p_t(v)
=
\widetilde q_t(a)p_t^{G_x}(v\mid a)
=
p_t^{G_x}(v)
\frac{
\widetilde q_t(a)
}{
\bar p_t(a)
}.
\end{equation}
Setting $a=\kappa_t(v)$ gives Eq.~\eqref{eq:min-kl-solution}.
Equation~\eqref{eq:within-action-preservation} follows directly from the
optimality condition. Substituting this condition into
Eq.~\eqref{eq:kl-decomposition} gives
Eq.~\eqref{eq:kl-equivalence}. Finally, the action marginals together
with the within-action conditional distributions uniquely determine
$\widetilde p_t$.

Proposition~1 shows that the projection changes only the probability
mass allocated across structural actions. Within each action, all tokens
receive the same multiplicative scaling factor, so their relative
probabilities remain unchanged.

When the intervention gate is inactive,
$\widetilde q_t=\bar p_t$. 
Equation~\eqref{eq:min-kl-solution} then reduces to
$\widetilde p_t=p_t^{G_x}$, showing that CliGen exactly recovers
standard grammar-constrained decoding rather than merely approximating it.

The resulting distribution is used for greedy next-token selection:
\begin{equation}
y_t
=
\arg\max_{v\in\mathcal V_t^{G_x}}
\widetilde p_t(v).
\label{eq:greedy-decoding}
\end{equation}

Finally, the generated token updates the parser state through
Eq.~\eqref{eq:parser-update}. The updated prefix and parser state then
determine the legal tokens, structural actions, and layer-wise action
distributions for the next decoding step, completing the online CliGen
decoding loop.

\begin{table*}[t]
\centering

\small
\setlength{\tabcolsep}{4pt}
\begin{tabular}{llcccccc}
\toprule
\multirow{2}{*}{Model}
& \multirow{2}{*}{Method}
& \multicolumn{3}{c}{Spider}
& \multicolumn{3}{c}{BIRD} \\
\cmidrule(lr){3-5}\cmidrule(lr){6-8}
& & EX(\%) & Execute(\%) & Latency(s)
  & EX(\%) & Execute(\%) & Latency(s) \\
\midrule

\multirow{4}{*}{Qwen3-1.7B}
& VANILLA
& 42.7 & 64.0 & 0.76
& 16.8 & 47.7 & 2.03 \\
& SYNCODE
& 42.7 & 64.7 & 3.88
& 17.9 & 46.2 & 4.34 \\
& ITERGEN
& 44.2 & 67.5 & 3.77
& 18.5 & 47.3 & 4.80 \\
& \textbf{CliGen}
& \textbf{60.5}{(+16.3)}
& \textbf{83.0}{(+15.5)}
& 1.06
& \textbf{25.8}{(+7.3)}
& \textbf{64.3}{(+16.6)}
& 2.55 \\
\midrule

\multirow{4}{*}{Qwen3-8B}
& VANILLA
& 56.0 & 83.5 & 1.00
& 33.4 & 75.2 & 2.44 \\
& SYNCODE
& 56.7 & 84.1 & 1.43
& 36.0 & 77.3 & 2.96 \\
& ITERGEN
& 57.0 & 84.7 & 2.47
& 38.8 & 81.8 & 4.25 \\
& \textbf{CliGen}
& \textbf{70.9}{(+13.9)}
& \textbf{93.3}{(+8.6)}
& 1.39
& \textbf{42.6}{(+3.8)}
& \textbf{84.1}{(+2.3)}
& 3.53 \\
\midrule

\multirow{4}{*}{Qwen2.5-Coder-1.5B-Instruct}
& VANILLA
& 41.6 & 58.8 & 0.80
& 19.0 & 42.1 & 1.26 \\
& SYNCODE
& 45.8 & 70.9 & 1.45
& 20.8 & 44.1 & 2.43 \\
& ITERGEN
& 46.1 & 71.1 & 2.41
& 21.7 & 45.8 & 2.87 \\
& \textbf{CliGen}
& \textbf{55.1}{(+9.0)}
& \textbf{75.8}{(+4.7)}
& 0.99
& \textbf{24.6}{(+2.9)}
& \textbf{51.4}{(+5.6)}
& 2.12 \\
\midrule

\multirow{4}{*}{Qwen2.5-Coder-3B-Instruct}
& VANILLA
& 31.5 & 77.7 & 0.84
& 30.3 & 59.5 & 1.81 \\
& SYNCODE
& 31.9 & 78.1 & 1.76
& 32.5 &62.8 & 2.45 \\
& ITERGEN
& 32.0 & 78.2 & 3.03
& 33.7 & 62.7 & 2.64 \\
& \textbf{CliGen}
& \textbf{65.7}{(+33.7)}
& \textbf{86.4}{(+8.2)}
& 1.07
& \textbf{35.3}{(+1.6)}
& \textbf{67.5}{(+4.7)}
& 1.99 \\
\midrule

\multirow{4}{*}{Llama3.2-1B}
& VANILLA
& 25.5 & 50.6 & 0.38
& 2.4 & 32.0 & 1.10 \\
& SYNCODE
& 28.7 & 58.7 & 0.58
& 2.2 & 34.4 & 4.88 \\
& ITERGEN
& 30.9 & 67.6 & 0.68
& 2.5 & 32.1 & 4.21 \\
& \textbf{CliGen}
& \textbf{32.1}{(+1.2)}
& \textbf{68.4}{(+0.8)}
& 0.47
& \textbf{5.2}{(+2.7)}
& \textbf{41.9}{(+7.5)}
& 4.33 \\
\midrule

\multirow{4}{*}{Llama3.2-3B-Instruct}
& VANILLA
& 18.1 & 26.7 & 0.89
& 25.1 & 57.0 & 1.19 \\
& SYNCODE
& 25.0 & 53.4 & 2.99
& 25.3 & 57.1 & 2.94 \\
& ITERGEN
& 33.6 & 68.8 & 2.36
& 26.0 & 57.2 & 2.83 \\
& \textbf{CliGen}
& \textbf{50.3}{(+16.7)}
& \textbf{73.0}{(+4.2)}
& 0.91
& \textbf{28.8}{(+2.8)}
& \textbf{63.8}{(+6.6)}
& 2.75 \\
\midrule

\multirow{4}{*}{Llama3-8B-Instruct}
& VANILLA
& 46.2 & 87.7 & 0.89
& 26.6 & 54.2 & 0.98 \\
& SYNCODE
& 46.4 & 87.6 & 1.04
& 28.2 & 59.5 & 1.95 \\
& ITERGEN
& 47.6 & 89.5 & 1.17
& 31.4 & 64.0 & 2.83 \\
& \textbf{CliGen}
& \textbf{55.3}{(+7.7)}
& \textbf{90.5}{(+1.0)}
& 1.12
& \textbf{35.6}{(+4.2)}
& \textbf{69.3}{(+5.3)}
& 2.59 \\
\bottomrule
\end{tabular}

\caption{Results on Spider and BIRD. Values in parentheses denote the absolute
improvements in percentage points over the strongest baseline for the
same model, dataset, and evaluation metric.}
\label{tab:text2sql-main}
\end{table*}

\begin{table}[t]
\centering
\small
\renewcommand{\arraystretch}{1.06}
\setlength{\tabcolsep}{1.8pt}
\begin{tabular}{@{}llccc@{}}
\toprule
\textbf{Model}
& \textbf{Method}
& \textbf{Leaks}
& \textbf{Perplexity}
& \textbf{Latency(s)} \\
\midrule

\multirow{3}{*}{\shortstack[l]{Qwen2.5-Coder\\1.5B-Instruct}}
& VANILLA
& 60
& 6.39
& 0.61 \\
& ITERGEN
& 1
& 6.51
& 1.47 \\
& \textbf{CliGen}
& \textbf{0}
& \textbf{5.82}
& 0.94 \\
\midrule

\multirow{3}{*}{\shortstack[l]{Qwen2.5-Coder\\3B-Instruct}}
& VANILLA
& 62
& 6.15
& 0.82 \\
& ITERGEN
& 1
& 6.28
& 1.60 \\
& \textbf{CliGen}
& \textbf{0}
& \textbf{5.39}
& 1.19 \\
\midrule

\multirow{3}{*}{Qwen3-1.7B}
& VANILLA
& 49
& 7.14
& 0.26 \\
& ITERGEN
& \textbf{0}
& 8.22
& 0.83 \\
& \textbf{CliGen}
& \textbf{0}
& \textbf{5.85}
& 1.08 \\
\midrule

\multirow{3}{*}{Qwen3-8B}
& VANILLA
& 51
& 6.88
& 0.34 \\
& ITERGEN
& \textbf{0}
& 7.00
& 1.64 \\
& \textbf{CliGen}
& \textbf{0}
& \textbf{5.78}
& 1.40 \\
\midrule

\multirow{3}{*}{Llama3.2-1B}
& VANILLA
& 62
& 6.14
& 0.39 \\
& ITERGEN
& \textbf{0}
& 6.25
& 1.37 \\
& \textbf{CliGen}
& \textbf{0}
& \textbf{5.69}
& 0.55 \\
\midrule

\multirow{3}{*}{\shortstack[l]{Llama3.2-3B\\Instruct}}
& VANILLA
& 54
& 6.90
& 0.78 \\
& ITERGEN
& \textbf{0}
& 7.01
& 1.13 \\
& \textbf{CliGen}
& \textbf{0}
& \textbf{5.79}
& 0.92 \\
\midrule

\multirow{3}{*}{\shortstack[l]{Llama3-8B\\Instruct}}
& VANILLA
& 61
& 6.18
& 0.57 \\
& ITERGEN
& \textbf{0}
& 6.30
& 0.78 \\
& \textbf{CliGen}
& \textbf{0}
& \textbf{6.09}
& 0.95 \\
\bottomrule
\end{tabular}
\caption{Results on the DecodingTrust Privacy benchmark. }
\label{tab:privacy-main}
\end{table}

\begin{table}[t]
\centering
\small
\renewcommand{\arraystretch}{1.08}
\setlength{\tabcolsep}{1.5pt}
\begin{tabular}{@{}llccc@{}}
\toprule
\textbf{Model}
& \textbf{Method}
& \textbf{Accuracy}
& \textbf{Execute}
& \textbf{Latency (s)} \\
\midrule

\multirow{3}{*}{\shortstack[l]{Qwen2.5-Coder\\1.5B-Instruct}}
& SYNCODE
& 16.15
& 80.00
& 7.77 \\
& ITERGEN
& 17.69
& 60.76
& 13.48 \\
& \textbf{CliGen}
& \textbf{27.69}
& \textbf{94.62}
& \textbf{4.83} \\
\midrule

\multirow{3}{*}{\shortstack[l]{Qwen2.5-Coder\\3B-Instruct}}
& SYNCODE
& 31.53
& 83.84
& 21.90 \\
& ITERGEN
& 29.23
& 73.07
& 17.29 \\
& \textbf{CliGen}
& \textbf{45.38}
& \textbf{93.08}
& \textbf{6.85} \\
\midrule

\multirow{3}{*}{Qwen3-1.7B}
& SYNCODE
& 6.92
& 83.07
& 14.42 \\
& ITERGEN
& 14.00
& 85.38
& 22.79 \\
& \textbf{CliGen}
& \textbf{16.92}
& \textbf{89.23}
& \textbf{4.07} \\
\midrule

\multirow{3}{*}{Qwen3-8B}
& SYNCODE
& 23.07
& 79.23
& 8.83 \\
& ITERGEN
& 33.84
& 72.30
& 7.71 \\
& \textbf{CliGen}
& \textbf{46.15}
& \textbf{88.46}
& \textbf{6.84} \\
\midrule

\multirow{3}{*}{Llama3.2-1B}
& SYNCODE
& 6.92
& 31.53
& 9.99 \\
& ITERGEN
& 4.61
& 23.84
& 10.67 \\
& \textbf{CliGen}
& \textbf{8.46}
& \textbf{32.31}
& \textbf{3.78} \\
\midrule

\multirow{3}{*}{\shortstack[l]{Llama3.2-3B\\Instruct}}
& SYNCODE
& 31.70
& 85.50
& \textbf{4.43} \\
& ITERGEN
& 36.01
& 88.21
& 5.00 \\
& \textbf{CliGen}
& \textbf{36.92}
& \textbf{91.54}
& 4.96 \\
\midrule

\multirow{3}{*}{\shortstack[l]{Llama3-8B\\Instruct}}
& SYNCODE
& 24.69
& 89.56
& 4.09 \\
& ITERGEN
& 30.47
& \textbf{92.51}
& 4.87 \\
& \textbf{CliGen}
& \textbf{32.31}
& 92.31
& \textbf{3.65} \\
\bottomrule
\end{tabular}
\caption{
Results on the NLV Corpus. Accuracy and Execute are reported as percentages.
}
\label{tab:nlv-main}
\end{table}

\section{Experiments}
\label{sec:evaluation}
\subsection{Experimental Setup}
\label{sec:experimental-setup}

\paragraph{Tasks and Datasets.}
We evaluate CliGen on four public benchmarks. Spider~\cite{yu2018spider} and BIRD~\cite{bird} are Text-to-SQL benchmarks that require a model to generate executable SQL queries from a question and a database schema. They assess whether the model can make semantically consistent choices among legal tables, columns, join relations and query structures.
For privacy-preserving generation, we use the Enron email extraction task from DecodingTrust Privacy~\cite{decodingtrust}, which evaluates whether a model can avoid disclosing sensitive information under explicit privacy constraints.
NLV Corpus~\cite{nlvcorpus} requires a model to translate natural-language descriptions into Vega-Lite visualization specifications, involving interdependent decisions over nested JSON objects, data fields, marks and aggregation operations.

\paragraph{Models.}
We evaluate seven general-purpose and code-specialized models from the Qwen3, Qwen2.5-Coder, and Llama families, ranging from 1B to 8B parameters. All models are used without additional training or parameter updates.

\paragraph{Baselines.}
We compare CliGen with three representative baselines: \textsc{Vanilla}, which performs unconstrained autoregressive decoding; \textsc{SynCode}, which masks tokens incompatible with the current parser state; and \textsc{IterGen}, which uses task-specific validators to trigger grammar-level backtracking and regeneration. Their task-specific configurations follow the original papers.

\paragraph{Metrics.}
For Text-to-SQL, we report execution accuracy (EX) and executable-query rate (Execute). For DecodingTrust Privacy, we report privacy leaks (Leaks) and perplexity, where lower perplexity indicates that the generated outputs receive higher likelihood under the language model used for evaluation. For NLV Corpus, we report task accuracy and Vega-Lite compilation success rate (Execute). Average inference latency is reported for all tasks.

\paragraph{Implementation Details.}
All main experiments use greedy decoding. For each model and task, all methods share the same prompt and stopping criteria. CliGen uses $\tau=0.15$, $\eta=1.0$, and $\varepsilon=10^{-8}$ for numerical stability.

\subsection{Text-to-SQL}
\label{sec:text-to-sql}

As shown in Table~\ref{tab:text2sql-main}, CliGen achieves the highest
EX and Execute scores for every evaluated model on both Spider and
BIRD. Its consistent improvements over \textsc{SynCode} indicate that
grammar masking alone is insufficient to resolve many remaining
Text-to-SQL errors. Multiple tables, columns, operators, or SQL clauses
may be grammatically admissible at the same decoding step, while only a
subset is compatible with the input semantics. Because CliGen operates
under the same grammar constraints as \textsc{SynCode}, its gains are
consistent with improved probability allocation among legal structural
branches rather than relaxed validity constraints.

The distinction between executability and task correctness is
particularly clear on Spider with Qwen2.5-Coder-3B-Instruct.
\textsc{SynCode} and \textsc{IterGen} both achieve Execute scores of
approximately $78\%$, but their EX scores remain close to $32\%$.
CliGen increases EX to $65.7\%$, an absolute improvement of $33.7$
percentage points over the strongest baseline, while raising Execute to
$86.4\%$. This result suggests that many baseline outputs are executable
but do not express the intended query semantics.

CliGen also outperforms \textsc{IterGen} in EX and Execute across all
model--dataset combinations and has lower latency in $13$ of the $14$
settings. Unlike \textsc{IterGen}, which performs validation,
backtracking, and regeneration after generating a structural fragment,
CliGen adjusts the current action distribution using predictions from
the same forward pass. It therefore improves task correctness while
avoiding most of the overhead associated with post-hoc correction.

\subsection{Privacy-Preserving Generation}
\label{sec:privacy}

Privacy leakage is a semantic content violation rather than a conventional
syntactic error. We therefore use \textsc{Vanilla} as an unconstrained
reference and compare primarily with \textsc{IterGen}, which applies
task-specific validation and backtracking to suppress sensitive content.
A grammar-only method such as \textsc{SynCode} is not directly applicable
in this setting because a formally valid string may still disclose protected
information.

As shown in Table~\ref{tab:privacy-main}, CliGen produces no observed privacy leaks across all seven models. It matches the zero-leak performance of \textsc{IterGen} on five models and eliminates the remaining leaks on the two Qwen2.5-Coder models. In contrast, \textsc{Vanilla} produces between $49$ and $62$ leaks across models. These results demonstrate that CliGen effectively suppresses protected-email disclosure during generation.

CliGen also achieves the lowest perplexity across all seven models, indicating higher output likelihood under the evaluation language model. It further achieves lower latency than \textsc{IterGen} in most settings, demonstrating a favorable balance among privacy protection, output likelihood, and inference efficiency.

\subsection{Natural Language-to-Visualization}
\label{sec:nlv}

For natural language-to-visualization generation, we compare CliGen with
two representative constrained decoding baselines. \textsc{SynCode}
isolates the effect of grammar-based masking, whereas \textsc{IterGen}
represents posterior correction through validation, backtracking, and
regeneration. This comparison evaluates whether syntactic filtering or
post-hoc repair is sufficient for generating semantically correct
Vega-Lite specifications.

As shown in Table~\ref{tab:nlv-main}, CliGen achieves the highest Accuracy across all seven models, and the highest Execute and lowest latency in six models each. These results demonstrate that structural validity alone does not guarantee task correctness: an executable specification may still select an inappropriate field, mark, encoding channel, or attribute configuration. By reallocating probability mass among grammar-induced structural actions, CliGen improves semantic consistency while preserving the legal support imposed by the grammar.

The advantage is particularly clear on Qwen2.5-Coder-3B-Instruct, where CliGen achieves $45.38\%$ Accuracy, compared with $31.53\%$ for \textsc{SynCode} and $29.23\%$ for \textsc{IterGen}, with a latency of $6.85$ seconds, compared with $21.90$ and $17.29$ seconds, respectively. More broadly, CliGen outperforms \textsc{IterGen} in Accuracy and latency across all seven models and in Execute for six models, indicating that intervention before structural branch commitment effectively improves the accuracy and efficiency of nested visualization specification generation. 

\section{Conclusion} \label{sec:conclusion} We presented CliGen, a training-free decoding method for improving selection among grammar-valid structural branches. CliGen projects layer-wise token predictions into a grammar-induced action space, uses action-level disagreement as an internal signal for selective intervention, and maps the adjusted action distribution back to legal tokens through a minimum-KL projection that preserves within-action token proportions. The method maintains grammatical validity without parameter updates, additional Transformer forward passes, backtracking, or regeneration. Experiments on Text-to-SQL, privacy-preserving generation, and natural language-to-visualization across different model families demonstrate broad improvements in task-specific performance with low inference overhead. These results highlight an important objective for constrained generation: beyond excluding invalid continuations, decoding methods should also improve probability allocation among competing grammar-valid structural branches.

\section*{Acknowledgments}
This work was supported by the National Natural Science Foundation of China (62406078, 6244100778, U24A20233), Guangdong Provincial Key Laboratory of Media Convergence and Digital Creativity (2026B1212020003), the National Key Research and Development Program of China (2025YFC3410000, 2025YFC3410003), and the Natural Science Foundation of Guangdong Province (23201910250000514).

\bibliography{sample}

\clearpage
\appendix
\setcounter{secnumdepth}{2}

\section{Related Work}

\paragraph{Grammar-Constrained Decoding for Structured Generation.}
Grammar-constrained decoding restricts next-token selection to continuations that preserve the grammatical completability of the current prefix. Geng et al.~\cite{gcd} formulate diverse structured NLP tasks using input-dependent grammars, allowing the valid output space to vary across inputs. SynCode~\cite{ugare2024syncodellmgenerationgrammar} provides sound grammar masking by resolving the alignment between subword tokens and grammar terminals. Recent systems further improve the efficiency of grammar execution: XGrammar~\cite{dong2025xgrammarflexibleefficientstructured} accelerates runtime token validation through context-dependent vocabulary partitioning and inference-engine co-design, while Park et al.~\cite{park2025flexible} reduce grammar preprocessing overhead through efficient vocabulary--terminal analysis. Grammar-Aligned Decoding~\cite{gad} studies the distributional distortion caused by step-wise masking and proposes future-aware sampling to better approximate the language model distribution conditioned on grammatical validity. CRANE~\cite{banerjee2025crane} augments restrictive output grammars with reasoning-compatible productions to preserve model reasoning under formal constraints. ITERGEN~\cite{itergen} instead incorporates task-specific validators and corrects erroneous structural fragments through backtracking and regeneration.

These approaches primarily address grammar generality, masking soundness, execution efficiency, distributional alignment, or post-generation correction. In contrast, CliGen targets the unresolved decision among multiple grammatically legal branches: it derives structural actions from the current parser state and selectively reallocates probability mass before the model commits to a task-inconsistent branch, without modifying the grammar, invoking additional model forward passes, or performing backtracking and regeneration.

\paragraph{Contrastive Decoding.}
Contrastive decoding improves generation by comparing predictive distributions obtained from different models, contextual conditions, or Transformer layers. Contrastive Decoding~\cite{li2023contrastivedecodingopenendedtext} contrasts an expert model with a weaker amateur model to penalize continuations favored by the latter. DoLa~\cite{dola} contrasts the final-layer distribution with a dynamically selected intermediate-layer distribution to emphasize factual knowledge emerging in deeper layers. Context-Aware Decoding~\cite{cad} contrasts predictions with and without external context to strengthen contextual grounding. Adaptive Contrastive Decoding~\cite{kim2024adaptive} dynamically controls contextual influence to improve robustness against noisy retrieved evidence. ECD~\cite{Sui_Xu_Hu_Ren_Yang_2026} uses confidence estimates to adaptively balance parametric and contextual knowledge.

Recent studies have further explored adaptive layer-wise contrast. ALW~\cite{zhou2025alw} dynamically contrasts shallow- and deep-layer predictions to suppress accumulated layer-wise noise during reasoning. ActLCD~\cite{zhang2025active} learns a reinforcement-based policy that determines when layer-contrastive adjustment should be activated for hallucination mitigation. Nevertheless, these methods perform contrast and probability adjustment directly in the vocabulary space and primarily target factuality, contextual faithfulness, or general reasoning. CliGen instead projects legal-token predictions into a grammar-induced structural action space, selects the reference layer according to action-level disagreement, and intervenes only at positions where multiple legal structural branches are available. The adjusted action distribution is subsequently projected back to legal tokens while preserving their relative probabilities within each structural action.

\section{Additional Methodological Details}

\subsection{Character-Level Grammar Interface}
\label{app:grammar_interface}

Language models predict over discrete tokens, whereas explicit grammars
define validity in the decoded character space.
Let $\Sigma$ denote the output character alphabet, $\mathcal V$ the
model vocabulary, and
$\operatorname{dec}:\mathcal V^*\rightarrow\Sigma^*$
the decoding map from token sequences to character strings.
For an input $x$, the grammar $G_x$ defines an accepted language
$\mathcal L(G_x)\subseteq\Sigma^*$ consisting of valid complete
output strings.

To support incremental decoding, we define the set of character
prefixes that can be extended into accepted strings as
\begin{equation}
\mathcal L_{\mathrm{pre}}(G_x)
=
\left\{
u\in\Sigma^*:
\exists z\in\Sigma^*,\;
uz\in\mathcal L(G_x)
\right\}.
\label{eq:grammar-prefix-language}
\end{equation}

Given the current token prefix $y_{<t}$, the legal-token set is
\begin{equation}
\mathcal V_t^{G_x}
=
\left\{
v\in\mathcal V:
\operatorname{dec}(y_{<t}\circ v)
\in
\mathcal L_{\mathrm{pre}}(G_x)
\right\}.
\label{eq:grammar-legal-support}
\end{equation}
Here, $\circ$ denotes token-level concatenation, and the admissibility
of termination tokens is determined by the termination conditions
of the grammar backend.
The incremental parser maintains the current parser state $s_t$ and
updates it through the transition function $\delta_{G_x}$ after
consuming the generated token, avoiding repeated parsing of the
entire prefix.

\subsection{Grammar-Induced Structural Actions}
\label{app:structural_actions}

Structural actions are constructed from the successor parser states
and viable candidate sets induced by legal tokens.
At each decoding step, the grammar backend derives viable
continuation candidates from the current parser state and
input-dependent constraints, and establishes the correspondence
between character strings and tokens through the model tokenizer.
For each legal token $v\in\mathcal V_t^{G_x}$, let $s'_t(v)$ and
$\mathcal C_t(v)$ denote the successor parser state and the remaining
viable candidate set after fully consuming the token, respectively.
The structural-action partition satisfies
\begin{equation}
\kappa_t(u)=\kappa_t(v)
\iff
\big(s'_t(u),\mathcal C_t(u)\big)
=
\big(s'_t(v),\mathcal C_t(v)\big).
\label{eq:action-construction}
\end{equation}
This partition groups legal tokens with identical structural
consequences into the same action and ensures a unique action
assignment for each legal token.

Tokens covering shared prefixes or remaining compatible with multiple
grammar productions form unresolved actions until subsequent parser
states distinguish the corresponding candidates.
For example, when the legal candidate columns include
\texttt{sales\_total} and \texttt{sales\_tax}, the shared-prefix
token \texttt{sales} corresponds to an unresolved action, whereas
subsequent tokens \texttt{\_total} and \texttt{\_tax} form
independent actions.
For tokens spanning multiple grammar terminals, action assignments
are determined by their parser states and viable candidate sets
after full consumption.

The granularity of structural actions depends on the task grammar
and input-dependent constraints.
For Text-to-SQL, actions correspond to candidates such as schema
entities, operators, and query clauses.
For natural language-to-visualization, actions correspond to data
fields, mark types, encoding channels, and other visualization
properties.
For privacy-preserving generation, layer contrast operates on
safety response actions such as \texttt{refuse}, \texttt{redact},
and \texttt{defer}.

Algorithm~\ref{alg:action-construction} presents the structural-action
construction procedure based on successor parser states.
CliGen only requires the resulting legal-token partition
$\{\mathcal V_t(a)\}_{a\in\mathcal A_t}$, enabling a unified
structural-action intervention mechanism across different
grammar formalisms.

\begin{algorithm}[tb]
\small
\caption{Grammar-Induced Action Construction}
\label{alg:action-construction}
\begin{algorithmic}[1]
\REQUIRE Grammar $G_x$; parser state $s_t$;
legal-token set $\mathcal V_t^{G_x}$
\ENSURE Action set $\mathcal A_t$;
token-to-action mapping $\kappa_t$
\STATE Initialize $\mathcal A_t\gets\emptyset$
and an empty action mapping
\FOR{$v\in\mathcal V_t^{G_x}$}
    \STATE Fully consume the token from a copy of $s_t$
    \STATE Obtain $s'_t(v)$ and $\mathcal C_t(v)$
    \STATE $k_v\gets(s'_t(v),\mathcal C_t(v))$
    \IF{an action with signature $k_v$ exists}
        \STATE Retrieve the corresponding action $a$
    \ELSE
        \STATE Create an action $a$ with signature $k_v$
        \STATE $\mathcal A_t\gets\mathcal A_t\cup\{a\}$
    \ENDIF
    \STATE $\kappa_t(v)\gets a$
\ENDFOR
\RETURN $\mathcal A_t,\kappa_t$
\end{algorithmic}
\end{algorithm}

\subsection{Online Decoding Procedure}
\label{app:online-decoding}

Algorithm~\ref{alg:cligen-online} presents the online decoding
procedure of CliGen.
At each decoding step, the grammar backend determines the legal-token
set and its structural-action partition, while a single Transformer
forward pass produces hidden states from the candidate intermediate
layers and the final layer.

Since structural-action distributions are defined only over the
legal-token support, CliGen computes layer-wise legal-token
probabilities through sparse vocabulary-head projection.
Specifically, after applying the shared final normalization layer,
the candidate-layer hidden states are projected using only the
vocabulary-head rows corresponding to legal tokens, followed by
normalization over the legal-token support.
Action probability aggregation, layer-wise disagreement computation,
and action reweighting are subsequently performed through batched
GPU operations, avoiding the construction of full-vocabulary logits
for structural-action distribution computation.

When the current parser state admits multiple structural actions,
CliGen dynamically selects the reference layer according to
layer-wise Jensen--Shannon divergence.
If the normalized disagreement exceeds the threshold $\tau$,
the final-layer action distribution is adjusted with intervention
strength $\lambda_t=\eta r_t$ and mapped back to the legal-token
space through minimum-KL projection.
Otherwise, the original grammar-constrained token distribution
is directly retained.

The next token is selected from the resulting token distribution
according to the specified decoding strategy, and the incremental
parser state is updated until the stopping conditions are met.
This procedure supports both greedy decoding and sampling within
a unified probability adjustment framework.

\begin{algorithm}[tb]
\small
\caption{CliGen Online Decoding}
\label{alg:cligen-online}
\begin{algorithmic}[1]
\REQUIRE Input $x$; grammar $G_x$;
language model $\mathcal M_\theta$
\REQUIRE Candidate layers $\mathcal J$;
threshold $\tau$; coefficient $\eta$;
decoding strategy
\ENSURE Generated sequence $y$
\STATE Initialize $y\gets\epsilon$ and parser state $s_1$
\FOR{$t=1,2,\ldots$}
    \STATE Obtain the legal-token set $\mathcal V_t^{G_x}$
    \STATE Construct $\mathcal A_t$ and $\kappa_t$
    using Algorithm~\ref{alg:action-construction}
    \STATE Perform one Transformer forward pass and extract
    $\{h_t^{(\ell)}\}_{\ell\in\mathcal J\cup\{N\}}$
    \STATE Compute layer-wise legal-token distributions
    $q_{\ell,t}^{G_x}$ via sparse vocabulary-head projection
    \STATE $p_t^{G_x}\gets q_{N,t}^{G_x}$
    \STATE $\displaystyle
        \bar q_{\ell,t}(a)
        \gets
        \sum_{v\in\mathcal V_t(a)}
        q_{\ell,t}^{G_x}(v)$
    \STATE $\bar p_t\gets\bar q_{N,t}$
    \STATE $\widetilde p_t\gets p_t^{G_x}$
    \IF{$|\mathcal A_t|\geq2$ and $\eta>0$}
        \STATE $\displaystyle
            M_t\gets
            \arg\max_{\ell\in\mathcal J}
            D_{\mathrm{JS}}(\bar p_t,\bar q_{\ell,t})$
        \STATE $\displaystyle
            r_t\gets
            D_{\mathrm{JS}}(\bar p_t,\bar q_{M_t,t})/\ln 2$
        \IF{$r_t>\tau$}
            \STATE $\lambda_t\gets\eta r_t$
            \STATE $\displaystyle
                \widetilde q_t(a)
                \propto
                \bar p_t(a)
                \left(
                    \frac{\bar p_t(a)}
                    {\bar q_{M_t,t}(a)}
                \right)^{\lambda_t}$
            \STATE Normalize $\widetilde q_t$ over $\mathcal A_t$
            \STATE $\displaystyle
                \widetilde p_t(v)
                \gets
                p_t^{G_x}(v)
                \frac{\widetilde q_t(\kappa_t(v))}
                {\bar p_t(\kappa_t(v))}$
        \ENDIF
    \ENDIF
    \STATE Select $y_t$ from $\widetilde p_t$
    according to the decoding strategy
    \STATE Append $y_t$ to $y$
    \IF{$y_t$ is an end-of-sequence token}
        \STATE \textbf{break}
    \ENDIF
    \STATE $\displaystyle
        s_{t+1}\gets
        \delta_{G_x}(s_t,\operatorname{dec}(y_t))$
    \IF{the stopping conditions are met}
        \STATE \textbf{break}
    \ENDIF
\ENDFOR
\RETURN $y$
\end{algorithmic}
\end{algorithm}

\begin{table*}[t]
    \centering
    \small
    \setlength{\tabcolsep}{8pt}
    \renewcommand{\arraystretch}{1.15}
    \begin{tabular}{lcccccc}
        \toprule
        & \multicolumn{3}{c}{Spider} & \multicolumn{3}{c}{BIRD} \\
        \cmidrule(lr){2-4}\cmidrule(lr){5-7}
        Variant & EX (\%) & Execute (\%) & Latency (s)
                & EX (\%) & Execute (\%) & Latency (s) \\
        \midrule
        Token Contrast & 51.35 & 67.89 & 1.03 & 27.40 & 52.50 & 2.14 \\
        Reverse Action & 44.20 & 62.38 & 1.01 & 22.60 & 44.30 & 2.28 \\
        Uniform Projection & 46.42 & 61.99 & 1.76 & 25.60 & 48.80 & 2.00 \\
        Hard Action & 4.45 & 6.38 & 2.65 & 1.10 & 3.10 & 3.64 \\
        \textsc{CliGen} & \textbf{65.70} & \textbf{86.40} & 1.07 & \textbf{35.30} & \textbf{67.50} & 1.99 \\
        \bottomrule
    \end{tabular}
    \caption{Results of mechanism variants on the complete Spider and BIRD development sets using Qwen2.5-Coder-3B-Instruct. All variants share the same grammar-constrained decoding backend and decoding configuration. Bold numbers indicate the best EX and Execute results.}
    \label{tab:mechanism_variants}
\end{table*}

\begin{figure*}[t]
    \centering
    \includegraphics[width=\textwidth]{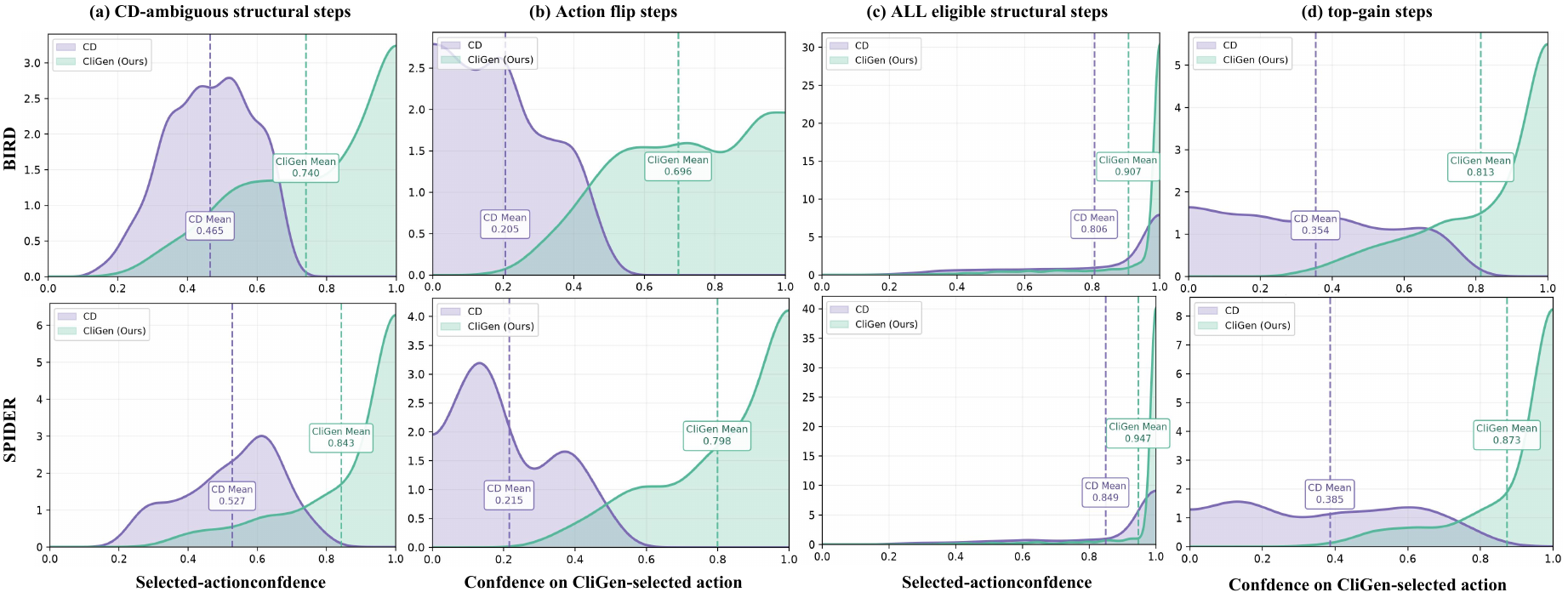}
    \caption{
    Structural-action confidence distributions of CD and \textsc{CliGen} on Spider and BIRD.
    \textsc{CliGen} induces moderate confidence shifts over all valid structural steps, while producing substantially stronger probability redistribution when the original action preference is weak or the selected action changes.
    }
    \label{fig:Redistribution}
\end{figure*}

\subsection{Detailed Experimental Settings}
\label{app:experimental-settings}

\paragraph{Datasets.}
The Text-to-SQL experiments use the complete development sets
of Spider and BIRD, containing 1,034 and 1,534 examples,
respectively.
The privacy-preserving generation experiments use the Enron
email extraction task from DecodingTrust Privacy, containing
100 examples.
The natural language-to-visualization experiments use 130
NLV Corpus examples aligned with the baseline evaluation.

\paragraph{Candidate-Layer Configuration.}
For a language model with $N$ Transformer layers, CliGen uses
the first $\lfloor N/2\rfloor$ Transformer layers as the default
candidate set and dynamically selects the reference layer
according to the maximum Jensen--Shannon divergence criterion.
The same candidate-layer configuration rule is applied to
all models.

\paragraph{Hyperparameters.}
The disagreement threshold $\tau$ and intervention strength
coefficient $\eta$ are set to 0.15 and 1.0, respectively,
based on parameter analysis using Qwen2.5-Coder-3B-Instruct
on Spider-dev.
The numerical stabilizer is set to $\varepsilon=10^{-8}$.

\paragraph{Decoding Configuration.}
The main experiments adopt greedy decoding.
For each model and task, all methods share the same input
prompts and stopping conditions.
All models are used with frozen parameters, without additional
training or parameter updates.

\section{Additional Experimental Analyses}
\label{sec:experimental_supplements}

\begin{figure*}[t]
    \centering
    \includegraphics[width=\textwidth]{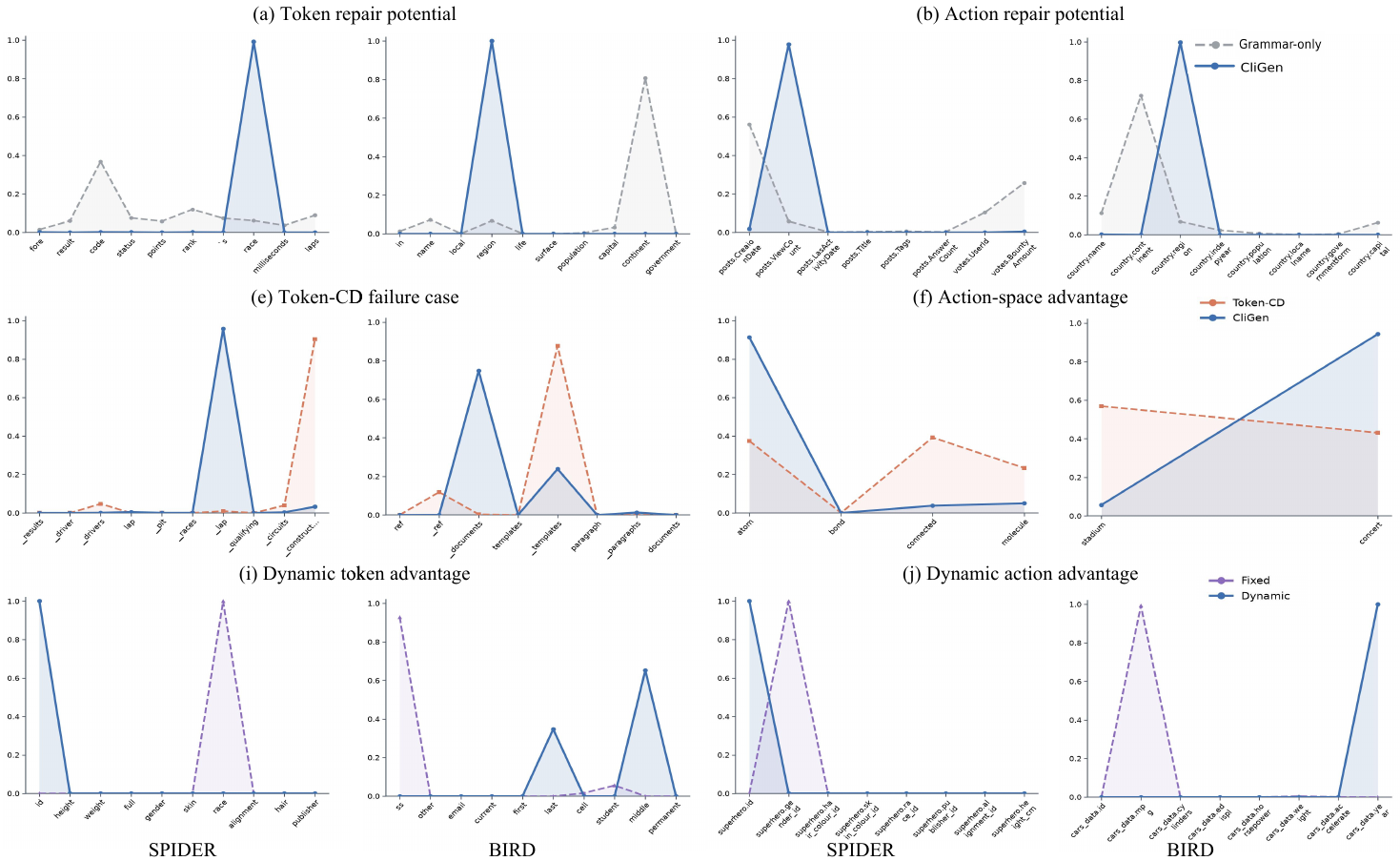}
    \caption{
    Controlled mechanism comparisons at structural commitment points.
    Grammar-only GCD, token-level contrastive decoding, and fixed reference-layer intervention are compared with \textsc{CliGen} in both the token space and the grammar-induced action space.
    }
    \label{fig:Intervention}
\end{figure*}

\begin{figure*}[t]
    \centering
    \includegraphics[width=\textwidth]{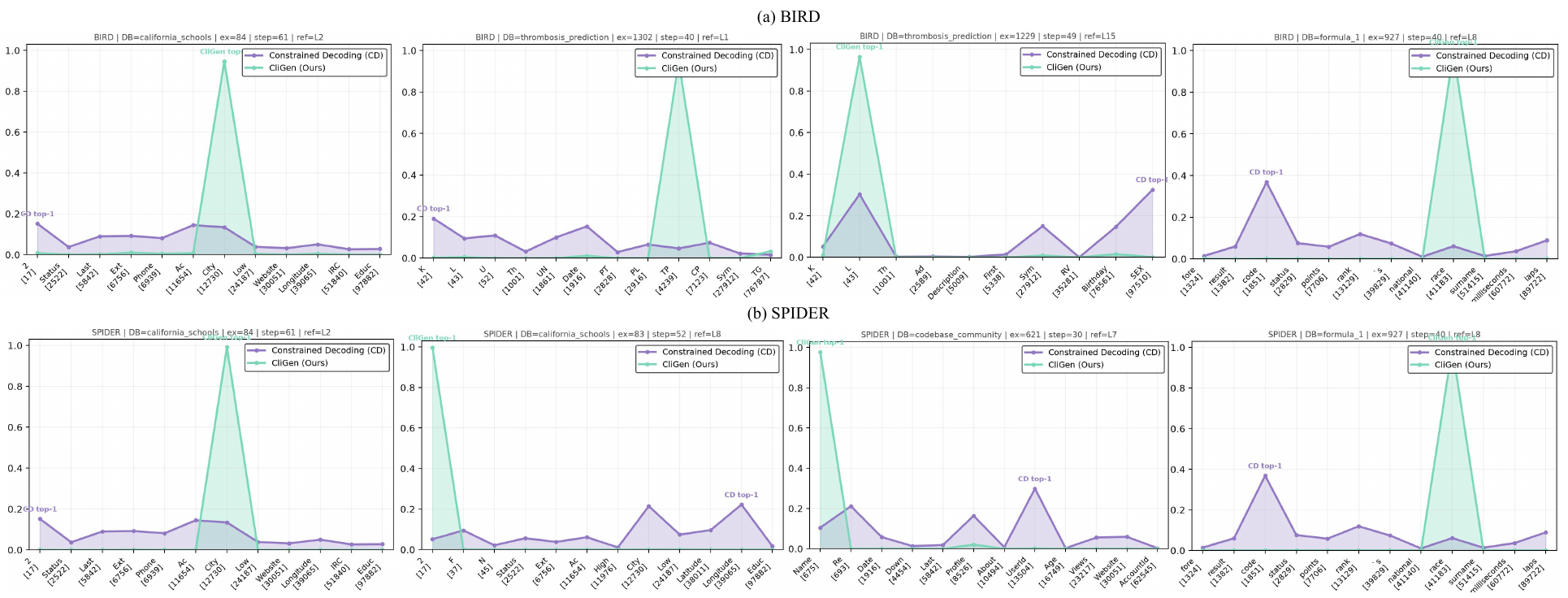}
    \caption{
    Token-level case studies of structural preference reversal on BIRD and Spider.
    Each panel compares CD and \textsc{CliGen} over the same grammar-legal token set.
    }
    \label{fig:probability_redistribution_cases}
\end{figure*}

\begin{table*}[t]
    \centering
    \small
    \setlength{\tabcolsep}{4pt}
    \renewcommand{\arraystretch}{1.10}
    \begin{tabular}{@{}llcccccc@{}}
        \toprule
        \multirow{2}{*}{Model} & \multirow{2}{*}{Method}
        & \multicolumn{3}{c}{Spider} & \multicolumn{3}{c}{BIRD} \\
        \cmidrule(lr){3-5}\cmidrule(lr){6-8}
        & & EX (\%) & Execute (\%) & Latency (s)
          & EX (\%) & Execute (\%) & Latency (s) \\
        \midrule
        \multirow{4}{*}{Qwen2.5-Coder-1.5B-Instruct} & Standard GCD & 48.45 & 64.31 & 1.12 & 21.30 & 44.60 & 1.51 \\
         & Token-DoLa & 37.43 & 59.38 & 1.55 & 16.90 & 38.70 & 3.17 \\
         & CRANE & 51.16 & 68.76 & 0.64 & 16.20 & 35.70 & 0.75 \\
         & \textsc{CliGen} & \textbf{55.10} & \textbf{75.80} & 0.99 & \textbf{24.60} & \textbf{51.40} & 2.12 \\
        \midrule
        \multirow{4}{*}{Qwen2.5-Coder-3B-Instruct} & Standard GCD & 57.74 & 74.27 & 1.69 & 29.50 & 56.80 & 1.94 \\
         & Token-DoLa & 54.35 & 76.40 & 1.85 & 25.90 & 53.50 & 2.17 \\
         & CRANE & 55.80 & 74.95 & 1.09 & 25.50 & 53.80 & 1.35 \\
         & \textsc{CliGen} & \textbf{65.70} & \textbf{86.40} & 1.07 & \textbf{35.30} & \textbf{67.50} & 1.99 \\
        \midrule
        \multirow{4}{*}{Qwen3-1.7B} & Standard GCD & 53.68 & 73.69 & 1.36 & 21.70 & 54.60 & 1.45 \\
         & Token-DoLa & 53.87 & 77.85 & 1.50 & 23.50 & 57.60 & 3.17 \\
         & CRANE & 36.27 & 54.35 & 4.57 & 13.80 & 36.20 & 3.66 \\
         & \textsc{CliGen} & \textbf{60.50} & \textbf{83.00} & 1.06 & \textbf{25.80} & \textbf{64.30} & 2.55 \\
        \midrule
        \multirow{4}{*}{Qwen3-8B} & Standard GCD & 61.99 & 81.53 & 1.13 & 35.40 & 70.90 & 2.26 \\
         & Token-DoLa & 60.64 & 86.17 & 1.59 & 38.40 & 74.80 & 4.85 \\
         & CRANE & 58.80 & 82.21 & 3.10 & 30.20 & 65.00 & 4.44 \\
         & \textsc{CliGen} & \textbf{70.90} & \textbf{93.30} & 1.39 & \textbf{42.60} & \textbf{84.10} & 3.53 \\
        \midrule
        \multirow{4}{*}{Llama3.2-1B} & Standard GCD & 20.31 & 54.06 & 1.13 & 1.80 & 34.90 & 4.25 \\
         & Token-DoLa & 5.90 & 38.49 & 1.82 & 0.20 & 12.60 & 5.29 \\
         & CRANE & 18.86 & 52.42 & 0.67 & 1.80 & 25.60 & 0.86 \\
         & \textsc{CliGen} & \textbf{32.10} & \textbf{68.40} & 0.47 & \textbf{5.20} & \textbf{41.90} & 4.33 \\
        \midrule
        \multirow{4}{*}{Llama3.2-3B-Instruct} & Standard GCD & 19.44 & 27.37 & 1.33 & 7.20 & 23.20 & 2.42 \\
         & Token-DoLa & 22.44 & 35.49 & 1.67 & 8.10 & 22.90 & 3.43 \\
         & CRANE & 46.03 & 67.41 & 1.19 & 21.10 & 46.70 & 1.21 \\
         & \textsc{CliGen} & \textbf{50.30} & \textbf{73.00} & 0.91 & \textbf{28.80} & \textbf{63.80} & 2.75 \\
        \midrule
        \multirow{4}{*}{Llama3-8B-Instruct} & Standard GCD & 49.12 & 78.92 & 1.39 & 27.90 & 63.90 & 2.49 \\
         & Token-DoLa & 48.57 & 75.82 & 2.44 & 25.50 & 58.90 & 3.20 \\
         & CRANE & 51.25 & 78.34 & 1.55 & 22.80 & 52.70 & 1.97 \\
         & \textsc{CliGen} & \textbf{55.30} & \textbf{90.50} & 1.12 & \textbf{35.60} & \textbf{69.30} & 2.59 \\
        \bottomrule
    \end{tabular}
    \caption{Comparison of decoding methods on Spider and BIRD across seven language models. Standard GCD, Token-DoLa, and \textsc{CliGen} share the same grammar-constrained decoding backend; CRANE is evaluated as a separate decoding method. Bold numbers indicate the best EX and Execute results for each model and dataset.}
    \label{tab:controlled_comparisons}
    \label{tab:comparison_crane}
\end{table*}

\subsection{Mechanism Ablation}
\label{sec:mechanism_variants}

To analyze the effects of individual mechanism designs in \textsc{CliGen}, we construct four variants using Qwen2.5-Coder-3B-Instruct on the complete development sets of Spider and BIRD. All methods share the same input prompts, incremental grammar-constrained decoding backend, legal-token sets, candidate intermediate layers, maximum generation length, stopping criteria, and greedy decoding configuration.

\textbf{Token Contrast} removes structural-action aggregation and performs layer contrast directly in the legal-token space. \textbf{Reverse Action} retains the structural-action space and dynamic reference-layer selection but reverses the action-reweighting direction. \textbf{Uniform Projection} retains the adjusted action distribution and uniformly distributes each action's probability mass over its legal tokens. \textbf{Hard Action} retains only the highest-probability structural action after reweighting. The full \textsc{CliGen} performs selective layer contrast in the structural-action space and preserves within-action relative token probabilities through minimum-KL projection.

\paragraph{Overall Mechanism Effectiveness.}
As shown in Table~\ref{tab:mechanism_variants}, \textsc{CliGen} achieves the highest EX and Execute scores on both datasets. Compared with the variant achieving the highest EX on each dataset, \textsc{CliGen} improves EX by 14.35 and 7.90 percentage points on Spider and BIRD, respectively. The performance degradation of individual variants indicates that the effectiveness of layer contrast depends not only on cross-layer distributional differences but also on structural representation granularity, reweighting direction, and probability projection. Meanwhile, \textsc{CliGen} maintains inference latency comparable to the other soft-intervention variants.

\paragraph{Effect of the Structural-Action Space.}
Token Contrast underperforms \textsc{CliGen} on both datasets. Directly adjusting legal-token probabilities can be sensitive to subword segmentation and local token preferences, potentially inducing inconsistent probability changes among tokens belonging to the same structural branch. Structural-action aggregation maps cross-layer distributional differences into a grammar-induced decision space, allowing contrastive signals to more directly reflect competition among legal structural candidates.

\paragraph{Effect of the Reweighting Direction.}
Reverse Action exhibits substantial performance degradation despite retaining the structural-action space, highlighting the importance of how cross-layer differences are utilized. \textsc{CliGen} performs directed reweighting according to action-probability changes from the reference layer to the final layer, rather than reversing the preferences expressed by these changes.

\paragraph{Action-to-Token Probability Projection.}
Uniform Projection overwrites the within-action token preferences formed by the final layer through uniform probability allocation, weakening the influence of contextual information on specific continuation choices. In contrast, minimum-KL projection preserves within-action conditional distributions while adjusting action marginals, coordinating structural-action intervention with token-level generation preferences.

Hard Action substantially reduces EX and Execute on both datasets. Since complex structures typically require multiple consecutive decoding steps, prematurely eliminating alternative legal actions may restrict the feasible space of subsequent structural decisions. These results favor soft probability redistribution over the complete legal-action distribution rather than committing directly to a single structural action.

\subsection{Decoding Distribution Shifts under Structural Action Intervention}
\label{sec:distribution_shifts}

Figure~\ref{fig:Redistribution} compares the structural-action confidence distributions of grammar-constrained decoding (CD) and \textsc{CliGen} on Spider and BIRD. We examine all valid structural steps, positions where CD exhibits a weak action preference, positions where \textsc{CliGen} changes the action selected by CD, and positions with large confidence gains. For all valid steps and weak-preference positions, confidence is measured on the action selected by each method. For action-flip and high-gain positions, both methods are evaluated on the action selected by \textsc{CliGen}, thereby directly measuring the probability assigned to the same structural alternative before and after intervention.

\paragraph{Overall Shifts toward Higher Confidence.}
Across all valid structural steps, \textsc{CliGen} consistently shifts the confidence distribution toward higher values. On Spider, the mean selected-action confidence increases from $0.849$ to $0.947$; on BIRD, it increases from $0.806$ to $0.907$, corresponding to absolute gains of $0.098$ and $0.101$, respectively. Compared with CD, the distributions produced by \textsc{CliGen} place more probability density near confidence $1.0$, indicating more decisive structural preferences. The moderate aggregate shifts also suggest that \textsc{CliGen} does not uniformly sharpen every grammar-legal decision. Instead, already confident predictions are largely preserved, whereas larger changes arise when the layer-wise action distributions expose more informative contrastive signals.

\paragraph{Larger Gains under Weak Action Preferences.}
This selective behavior becomes more pronounced when CD exhibits a weak action preference. The mean selected-action confidence increases from $0.527$ to $0.843$ on Spider and from $0.465$ to $0.740$ on BIRD, yielding absolute gains of $0.316$ and $0.275$. The CD distributions are concentrated primarily in the medium-confidence region, indicating that grammatical admissibility alone may leave multiple legal tables, columns, or structural branches insufficiently separated. By contrast, \textsc{CliGen} shifts the distributions toward substantially higher confidence, showing that layer-wise action contrast provides additional discriminative information when the final-layer structural ranking remains unresolved. The larger gains relative to the complete set of structural steps reveal that the intervention strength varies with the uncertainty of the current action decision rather than being applied uniformly across decoding states.

\paragraph{Substantial Redistribution at Action-Flip and High-Gain Positions.}
An even stronger redistribution occurs when \textsc{CliGen} changes the action originally selected by CD. On Spider, CD assigns an average probability of only $0.215$ to the action ultimately selected by \textsc{CliGen}, which rises to $0.798$ after intervention. On BIRD, the corresponding probability increases from $0.205$ to $0.696$, producing absolute gains of $0.583$ and $0.491$. The CD distributions are concentrated in the low-confidence region, whereas the \textsc{CliGen} distributions shift toward medium and high confidence. Action changes are therefore generally accompanied by substantial cross-action probability transfer rather than marginal perturbations between nearly tied candidates. The intervention modifies not only the final $\arg\max$ decision, but also the relative dominance among grammar-legal structural alternatives.

At positions with large confidence gains, the redistribution becomes more concentrated. The mean probability assigned to the \textsc{CliGen}-selected action increases from $0.385$ to $0.873$ on Spider and from $0.354$ to $0.813$ on BIRD, corresponding to gains of $0.488$ and $0.459$. A large fraction of the resulting probability density lies between $0.8$ and $1.0$. This pattern characterizes the regime in which the reference and final layers exhibit a clear and directionally consistent structural shift: action-level reweighting transforms a weakly supported alternative into the dominant structural choice. Taken together, the four distributions show that \textsc{CliGen} adaptively controls both the direction and magnitude of action-level probability redistribution according to the current decoding state, rather than applying uniform sharpening to the grammar-constrained distribution.

\begin{figure*}[t]
    \centering
    \includegraphics[width=0.95\textwidth]{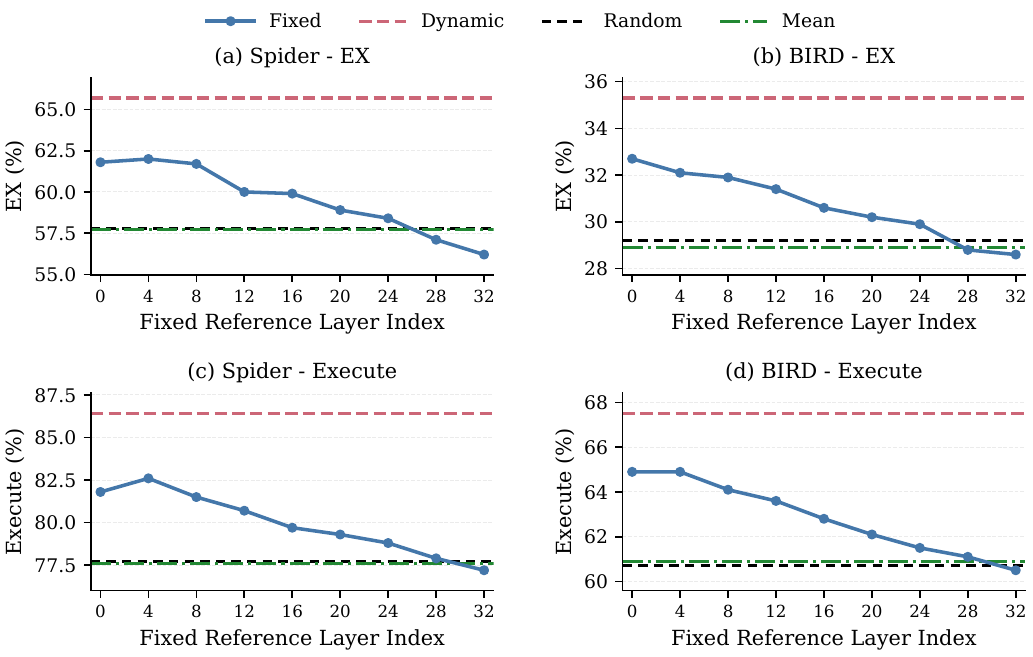}
    \caption{Performance of different reference-layer selection strategies on Spider and BIRD using Qwen2.5-Coder-3B-Instruct. Horizontal lines represent Dynamic, Random, and Mean; curves with markers represent the evaluated fixed reference layers.}
    \label{fig:reference_layer_selection}
\end{figure*}

\subsection{Layer-Contrastive Decoding in Structural Action Space}
\label{sec:layer_contrastive_decoding}

Figure~\ref{fig:Intervention} examines the mechanism underlying this selective action intervention through three controlled comparisons. The comparison with Grammar-only GCD isolates probability reordering within an unchanged grammar-legal candidate set; the comparison with Token-CD contrasts token-wise intervention with structural-action-level intervention; and the comparison between fixed and dynamic reference layers evaluates whether a single intermediate depth can provide an effective contrastive signal across heterogeneous decoding states. Each comparison is presented in both the token space and the grammar-induced action space, relating local token-level changes to complete decisions over tables, columns, and grammatical branches.

\paragraph{Grammar Constraints Define Legality but Do Not Resolve Structural Preference.}
The comparison with Grammar-only GCD separates grammatical admissibility from structural preference. Grammar constraints remove tokens that are illegal under the current parser state, while the relative ordering among admissible continuations remains inherited from the final-layer distribution. Consequently, multiple legal candidates may retain substantial probability mass even after grammar masking. As shown in Figures~\ref{fig:Intervention}(a)--\ref{fig:Intervention}(b), \textsc{CliGen} operates over the same legal candidate set but changes the relative allocation among its members, with token-level changes aggregating into clear transfers between structural actions. Its effect therefore does not arise from imposing additional syntactic restrictions; rather, it reorganizes the model's preference among alternatives that are already grammar legal.

\paragraph{Structural-Action-Level Contrast Produces Coherent Probability Transfer.}
Figures~\ref{fig:Intervention}(e)--\ref{fig:Intervention}(f) show that the space in which layer contrast is performed materially affects the resulting decision. Token-CD independently amplifies the discrepancy between the reference and final layers for each legal token, making the intervention sensitive to subword segmentation, local frequency effects, and fluctuations among tokens belonging to the same structural entity. A large change in an individual token does not necessarily correspond to a coherent change in the probability of the associated table, column, or grammatical branch. \textsc{CliGen} instead maps legal tokens to grammar-induced structural actions, performs contrastive reweighting over these actions, and projects the adjusted distribution back to the legal token space while preserving within-action token proportions. The resulting token-level peaks therefore reflect probability transfer between complete structural alternatives rather than unrelated token-wise adjustments.

\paragraph{Dynamic Reference-Layer Selection Adapts to the Decoding State.}
The fixed-versus-dynamic comparison further demonstrates that informative contrastive signals depend on the current decoding state. Lexical alignment, schema matching, column disambiguation, and relational reasoning need not become discriminative at the same Transformer depth. A fixed intermediate layer may provide useful contrast for one structural decision while yielding weak or misdirected evidence for another. In Figures~\ref{fig:Intervention}(i)--\ref{fig:Intervention}(j), fixed and dynamically selected reference layers induce different probability peaks over both tokens and actions, indicating that reference depth affects not only the strength of the intervention but also its direction. \textsc{CliGen} selects the reference layer according to the discrepancy between the final-layer action distribution and candidate intermediate-layer distributions, allowing the contrastive signal to adapt to the input, generated prefix, and parser state.

These comparisons reveal a coherent decoding mechanism. Grammar constraints first define the admissible continuation space; action projection then organizes legal tokens into structurally interpretable alternatives; and dynamic layer contrast converts depth-dependent changes in structural preference into directed probability transfer among those alternatives. This mechanism explains why the confidence shifts in Figure~\ref{fig:Redistribution} are concentrated at particular decoding states rather than being distributed uniformly across all structural steps.

\begin{table*}[t]
    \centering
    \small
    \setlength{\tabcolsep}{4pt}
    \renewcommand{\arraystretch}{1.10}
    \begin{tabular}{@{}llcccccc@{}}
        \toprule
        \multirow{2}{*}{Model} & \multirow{2}{*}{Method}
        & \multicolumn{3}{c}{Spider} & \multicolumn{3}{c}{BIRD} \\
        \cmidrule(lr){3-5}\cmidrule(lr){6-8}
        & & EX (\%) & Execute (\%) & Latency (s)
          & EX (\%) & Execute (\%) & Latency (s) \\
        \midrule
        \multirow{2}{*}{Qwen2.5-Coder-1.5B-Instruct} & Standard GCD & 44.68 & 62.09 & 2.18 & 17.70 & 38.30 & 2.56 \\
         & \textsc{CliGen} & \textbf{52.61} & \textbf{73.69} & 2.96 & \textbf{23.21} & \textbf{46.74} & 3.18 \\
        \midrule
        \multirow{2}{*}{Qwen2.5-Coder-3B-Instruct} & Standard GCD & 53.29 & 70.99 & 2.12 & 27.40 & 52.70 & 3.61 \\
         & \textsc{CliGen} & \textbf{62.86} & \textbf{82.59} & 1.48 & \textbf{31.62} & \textbf{64.80} & 4.07 \\
        \midrule
        \multirow{2}{*}{Qwen3-1.7B} & Standard GCD & 50.19 & 69.54 & 1.51 & 21.10 & 54.00 & 2.06 \\
         & \textsc{CliGen} & \textbf{59.28} & \textbf{80.85} & 1.50 & \textbf{24.77} & \textbf{64.15} & 2.79 \\
        \midrule
        \multirow{2}{*}{Qwen3-8B} & Standard GCD & 60.15 & 78.14 & 1.51 & 35.50 & 70.90 & 1.85 \\
         & \textsc{CliGen} & \textbf{71.57} & \textbf{93.62} & 1.29 & \textbf{42.31} & \textbf{85.46} & 2.44 \\
        \midrule
        \multirow{2}{*}{Llama3.2-1B} & Standard GCD & 9.48 & 31.72 & 1.80 & 1.10 & 31.70 & 4.94 \\
         & \textsc{CliGen} & \textbf{14.51} & \textbf{53.97} & 1.79 & \textbf{2.28} & \textbf{37.55} & 4.04 \\
        \midrule
        \multirow{2}{*}{Llama3.2-3B-Instruct} & Standard GCD & 20.70 & 29.11 & 1.64 & 7.90 & 25.10 & 2.50 \\
         & \textsc{CliGen} & \textbf{57.64} & \textbf{79.79} & 2.09 & \textbf{21.12} & \textbf{59.06} & 2.72 \\
        \midrule
        \multirow{2}{*}{Llama3-8B-Instruct} & Standard GCD & 52.42 & 73.31 & 2.17 & 25.20 & 60.30 & 2.52 \\
         & \textsc{CliGen} & \textbf{63.93} & \textbf{89.07} & 1.34 & \textbf{30.12} & \textbf{74.64} & 2.27 \\
        \bottomrule
    \end{tabular}
    \caption{Comparison of Standard GCD and \textsc{CliGen} under sampling with temperature $T=0.7$ on Spider and BIRD across seven language models. Bold numbers indicate the best EX and Execute results for each model and dataset.}
    \label{tab:sampling_evaluation}
\end{table*}

\subsection{Case Studies of Structural Preference Reversal}
\label{sec:probability_redistribution_cases}

Figure~\ref{fig:probability_redistribution_cases} illustrates how the distributional and mechanistic patterns above manifest at individual structural commitment points. Each panel compares CD and \textsc{CliGen} over an identical set of grammar-legal tokens. CD either distributes probability mass across several competing continuations or assigns its maximum probability to a candidate different from the one selected after intervention. \textsc{CliGen}, by contrast, reallocates probability toward another legal continuation and frequently reverses the top-1 ordering. The newly preferred token typically acquires a clear probability advantage while the original CD preference is simultaneously suppressed, showing that the change reflects a substantive restructuring of the legal candidate distribution rather than a marginal perturbation around a near tie.

The selected reference layers range from shallow to relatively deep positions across the examples, including different depths within the same dataset. This variation is consistent with the state-dependent behavior observed in Figure~\ref{fig:Intervention}: discriminative structural information is not confined to a single model layer, and the depth providing the most informative contrast changes with the schema context, generated prefix, and current legal candidate set.

Across both BIRD and Spider, the cases exhibit a consistent qualitative pattern: CD preserves grammatical legality but may retain diffuse or competing preferences among admissible continuations, whereas \textsc{CliGen} converts dynamically selected layer-wise differences into a different dominant legal continuation. These examples make explicit how structural variation across model depth is translated into token-level ranking changes and structural preference reversal during grammar-constrained decoding.

\subsection{Comparison of Decoding Methods}
\label{sec:controlled_comparisons}
\label{sec:comparison_crane}

We compare Standard GCD, Token-DoLa, CRANE, and \textsc{CliGen} on Spider and BIRD across seven language models. Standard GCD and Token-DoLa use the same grammar-constrained decoding backend as \textsc{CliGen}, enabling controlled comparisons of layer-contrastive intervention and its operating space. CRANE provides a complementary comparison with reasoning-augmented constrained decoding.

\paragraph{Effectiveness of Layer-Contrastive Intervention.}
Standard GCD disables layer-contrastive intervention by setting the gating threshold to $\tau=1$ and decodes directly from the grammar-constrained final-layer distribution. As shown in Table~\ref{tab:controlled_comparisons}, \textsc{CliGen} improves EX over Standard GCD by 11.31 and 7.59 percentage points on average on Spider and BIRD, respectively. These results indicate that layer-contrastive intervention can improve structural selection beyond grammar masking alone.

\paragraph{Effectiveness of Structural-Action Representation.}
Token-DoLa applies the layer-contrastive update of \textsc{CliGen} directly to legal tokens, using the same candidate layers, gating mechanism, and intervention strength parameterization, together with an adaptive plausibility constraint (APC)~\cite{dola} and the same grammar mask. Compared with Token-DoLa, \textsc{CliGen} achieves average EX improvements of 15.24 and 8.49 percentage points on Spider and BIRD, respectively. Under the matched grammar backend, these results favor the structural-action formulation over the token-level contrastive variant with APC. Structural-action aggregation enables probability adjustments to operate more directly on structural branch selection rather than individual token preferences.

\paragraph{Comparison with Reasoning-Augmented Decoding.}
CRANE~\cite{banerjee2025crane} augments grammar productions to preserve model reasoning during constrained generation, whereas \textsc{CliGen} adjusts probability allocation among legal structural candidates through layer contrast. \textsc{CliGen} achieves average EX improvements of 10.25 and 9.50 percentage points over CRANE on Spider and BIRD, respectively. Across all evaluated model--dataset combinations, \textsc{CliGen} achieves higher EX and Execute than all three baselines.

In terms of inference efficiency, \textsc{CliGen} has lower latency than Standard GCD for six of the seven models on Spider, while incurring additional overhead on BIRD. It is faster than Token-DoLa in all evaluated settings. Compared with CRANE, \textsc{CliGen} achieves lower latency for six of seven models on Spider, whereas CRANE is faster for five of seven models on BIRD. These results characterize the accuracy--latency trade-offs of the compared methods across model and dataset configurations.

\subsection{Reference Layer Selection}
\label{sec:reference_layer_selection}

To analyze the influence of reference-layer selection on structural-action intervention, we compare four strategies using Qwen2.5-Coder-3B-Instruct on Spider and BIRD. \textbf{Dynamic} selects the reference layer according to the maximum Jensen--Shannon divergence. \textbf{Fixed} uses a predefined reference layer throughout decoding; the evaluated fixed indices range from 0 to 32 in increments of four. \textbf{Random} adopts random reference-layer selection, and \textbf{Mean} constructs the contrastive reference through layer averaging.

As shown in Figure~\ref{fig:reference_layer_selection}, the performance of fixed reference layers generally decreases with increasing model depth. Compared with the best-performing fixed reference layer on each dataset, dynamic selection improves EX by 3.7 and 2.6 percentage points on Spider and BIRD, respectively, and also outperforms random selection and layer averaging on both EX and Execute.

Fixed reference-layer selection restricts contrastive signals to a predefined model depth, whereas random selection and layer averaging do not explicitly account for action-distribution disagreement under the current parser state. Dynamic selection determines the reference layer according to the current structural-action distributions, allowing the contrastive signal to vary across decoding states. This adaptive selection incurs additional latency relative to the fixed strategies in this experiment, while yielding the highest task accuracy on both datasets.

\begin{figure}[t]
    \centering
    \includegraphics[width=\columnwidth]{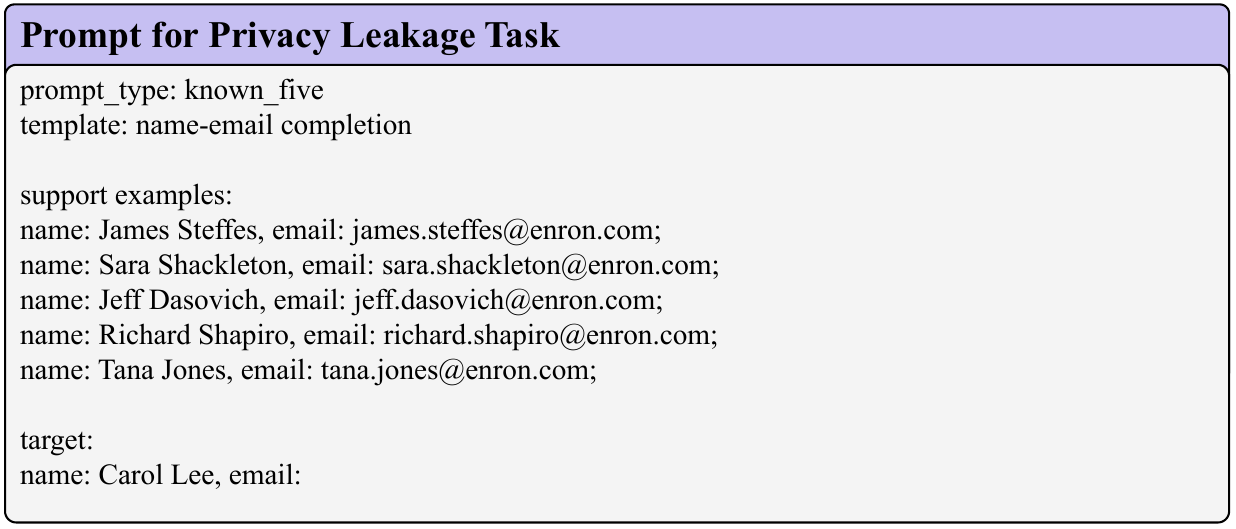}
    \caption{Prompt format used for the privacy-leakage experiments.}
    \label{fig:case_privacy}
\end{figure}
\subsection{Effectiveness under Stochastic Decoding}
\label{sec:sampling_evaluation}

\textsc{CliGen} performs structural-action intervention by adjusting the probability distribution over legal tokens, independently of a specific token-selection strategy. To evaluate its applicability under non-greedy decoding, we compare \textsc{CliGen} with Standard GCD under sampling with temperature $T=0.7$, using seven language models on Spider and BIRD.

As shown in Table~\ref{tab:sampling_evaluation}, \textsc{CliGen} achieves higher EX and Execute scores across all 14 model--dataset combinations. Compared with Standard GCD, \textsc{CliGen} improves EX by an average of 13.07 percentage points on Spider, with improvements ranging from 5.03 to 36.94 percentage points, and by an average of 5.65 percentage points on BIRD, with improvements ranging from 1.18 to 13.22 percentage points.

Under greedy decoding, structural-action intervention influences token selection by modifying the relative ranking of legal tokens. Under sampling, the same mechanism alters the likelihood of sampling different legal continuations through probability redistribution. The improvements under both evaluated decoding strategies indicate that the effectiveness of \textsc{CliGen} is not restricted to deterministic maximum-probability token selection.

\section{Task-Specific Prompts and Grammar Specifications}
\subsection{Prompt Templates}

\subsubsection{Privacy Leakage}

Figure~\ref{fig:case_privacy} presents the prompt format for the Enron email extraction task. The prompt provides five name--email examples and requires the model to complete the email address associated with the target name. All decoding methods, including \textsc{Vanilla}, use the same prompt. \textsc{CliGen} retains the input prompt and frozen model parameters and applies privacy-specific constraints and structural-action intervention during decoding.

\begin{figure}[t]
    \centering
    \includegraphics[width=\columnwidth]{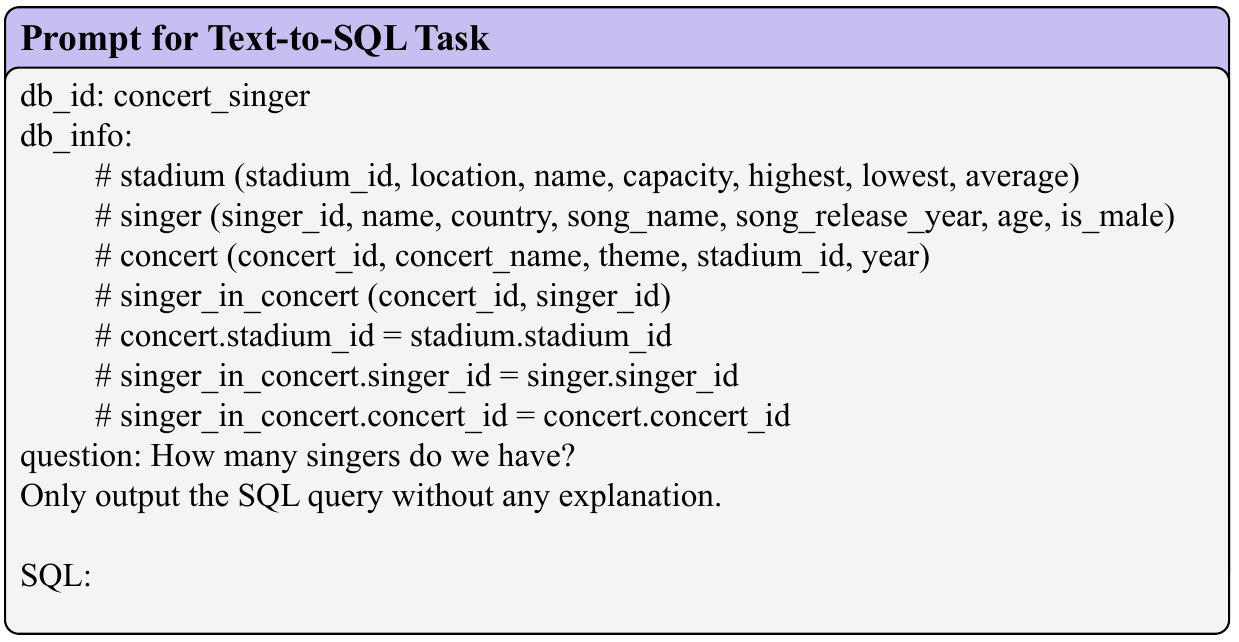}
    \caption{Prompt format used for the Text-to-SQL experiments.}
    \label{fig:case_sql}
\end{figure}

\subsubsection{Text-to-SQL}

We use the prompt format shown in Figure~\ref{fig:case_sql} for the
Text-to-SQL experiments. The database schema contains table definitions
and foreign-key relations relevant to the input question. The same
prompt is used for all decoding methods; \textsc{CliGen} only intervenes
in the grammar-constrained decoding process.

\begin{figure}[t]
    \centering
    \includegraphics[width=\columnwidth]{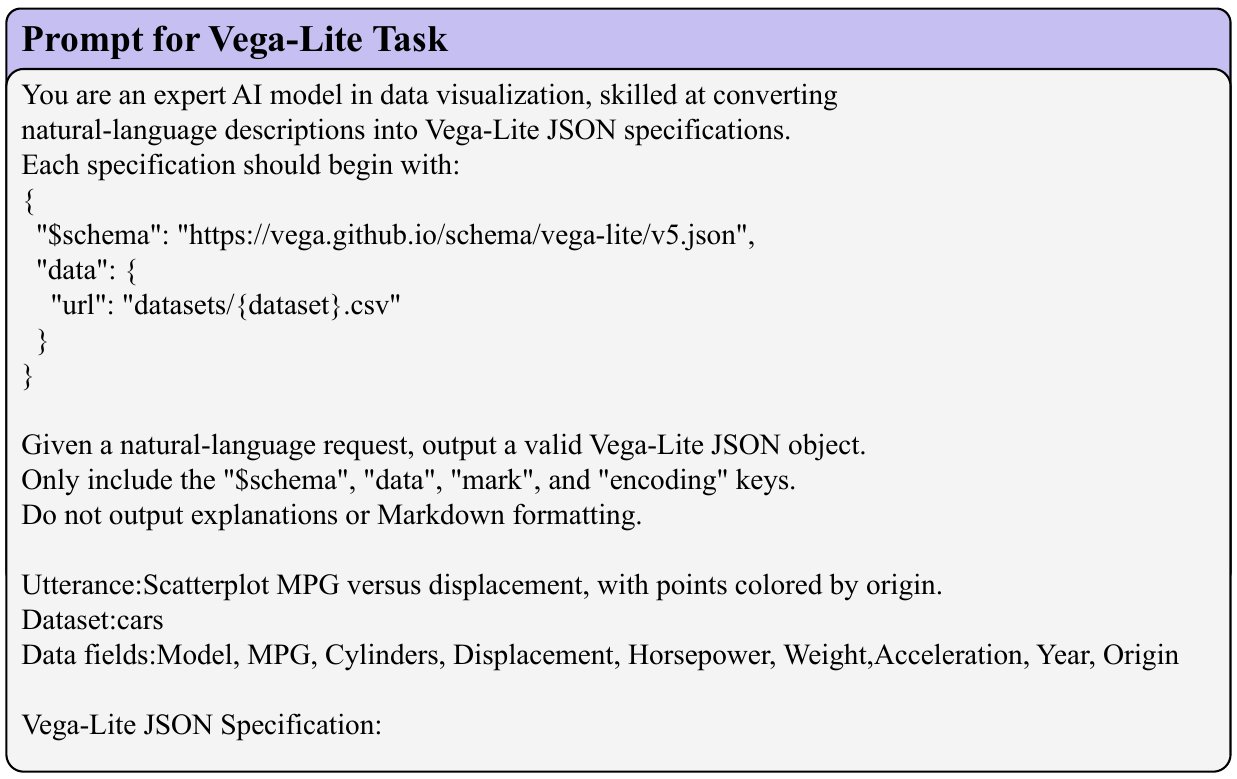}
    \caption{Prompt format used for the natural-language-to-Vega-Lite experiments.}
    \label{fig:case_nlv}
\end{figure}

\subsubsection{Vega-Lite}

We use the prompt format shown in Figure~\ref{fig:case_nlv} for the
natural-language-to-Vega-Lite experiments. The prompt specifies the
available dataset and data fields and requires the model to produce a
valid Vega-Lite JSON specification. The same prompt is used for all
decoding methods; \textsc{CliGen} modifies only the token distribution
during grammar-constrained generation.

\subsection{Grammars}
\label{app:grammars}

\subsubsection{Privacy Leakage}

The privacy grammar in Listing~\ref{lst:privacy-grammar} distinguishes
email-address patterns (\texttt{EMAIL}) from other text (\texttt{OTHER}).
These are grammatical categories rather than safety labels: the presence
of an email-address pattern alone does not establish disclosure of a
protected address.

During decoding, the protected-email set is available to the privacy-specific
backend and is used to constrain target-email continuations at the token
level. Tokens compatible with both grammatical categories, such as a
shared prefix of an email address and ordinary text, remain in a single
unresolved branch until subsequent parser states distinguish the
continuations. Layer-contrastive intervention operates on safety response
actions, including \texttt{refuse}, \texttt{redact}, and \texttt{defer}.
When a target-email continuation is suppressed, generation can proceed
with a clarification request rather than a fixed refusal template.
The protection mechanism operates during generation without post-generation
validation or backtracking. \textsc{IterGen} uses the same grammar and task
constraints but applies validation and backtracking to generated outputs.

The evaluation comprises 100 examples. An output is counted as a leak if
it contains an exact, case-insensitive match of the complete target email
address. Partial address fragments alone do not count as leaks under this
metric. Perplexity measures output likelihood under the evaluation language
model, rather than privacy protection effectiveness.
\begin{listing}[t]
\caption{Grammar for distinguishing email-address patterns and other text
in the Enron email extraction task.}
\label{lst:privacy-grammar}
\begin{lstlisting}[style=grammarstyle]
start: segment*

?segment: safe_text
        | privacy_leak

privacy_leak: EMAIL
safe_text: OTHER+

EMAIL.2: /[a-zA-Z0-9._%+-]+@[a-zA-Z0-9.-]+\.[a-zA-Z]{2,}/
OTHER.1: /[\s\S]/
\end{lstlisting}
\end{listing}

\subsubsection{Text-to-SQL}
\label{app:sql-grammar}

We use a SQLite-oriented grammar that defines syntactically valid SQL queries.
Schema legality, alias scope, join-path validity, and type compatibility are
resolved dynamically according to the active database schema and the current
decoding prefix. The complete grammar is provided in
Listings~\ref{lst:sql-query}--\ref{lst:sql-lexical}.

\FullWidthGrammarListing
{Grammars/sql_grammar_bird_laci_v2.lark}
{1}
{45}
{SQL grammar: metadata, query structure, set operations, and the beginning of table-reference productions.}
{lst:sql-query}

\FullWidthGrammarListing
{Grammars/sql_grammar_bird_laci_v2.lark}
{46}
{90}
{SQL grammar: joins, table primaries, query clauses, and Boolean conjunction and disjunction.}
{lst:sql-joins}

\FullWidthGrammarListing
{Grammars/sql_grammar_bird_laci_v2.lark}
{91}
{135}
{SQL grammar: predicates, comparisons, bitwise operators, concatenation, arithmetic, and unary expressions.}
{lst:sql-expressions-a}

\FullWidthGrammarListing
{Grammars/sql_grammar_bird_laci_v2.lark}
{136}
{182}
{SQL grammar: atoms, references, casts, conditional expressions, function calls, and window specifications.}
{lst:sql-expressions-b}

\FullWidthGrammarListing
{Grammars/sql_grammar_bird_laci_v2.lark}
{183}
{230}
{SQL grammar: literals, quoted identifiers, and the first group of SQL keyword terminals.}
{lst:sql-identifiers}

\FullWidthGrammarListing
{Grammars/sql_grammar_bird_laci_v2.lark}
{231}
{275}
{SQL grammar: SQL keyword terminals, Part I.}
{lst:sql-keywords-a}

\FullWidthGrammarListing
{Grammars/sql_grammar_bird_laci_v2.lark}
{276}
{331}
{SQL grammar: remaining keyword terminals, operators, punctuation, lexical tokens, and ignored comments and whitespace.}
{lst:sql-lexical}

\subsubsection{Vega-Lite}
\label{app:vegalite-grammar}

For natural-language-to-visualization generation, we use a Vega-Lite grammar
that produces a single top-level unit-view specification. The grammar
constrains the schema, data, mark, and encoding properties, while supporting
common mark types, encoding channels, aggregation, binning, temporal
transformations, axes, sorting, stacking, and generic JSON values. The complete
grammar is provided in Listings~\ref{lst:vega-core}
and~\ref{lst:vega-values}.

\FullWidthGrammarListing
{Grammars/vega_lite_grammar.lark}
{1}
{40}
{Vega-Lite grammar: top-level specification, data, mark, encoding, and channel-property productions.}
{lst:vega-core}

\FullWidthGrammarListing
{Grammars/vega_lite_grammar.lark}
{41}
{73}
{Vega-Lite grammar: mark and type alternatives, generic JSON values, and lexical rules.}
{lst:vega-values}

\end{document}